\documentclass[11pt,letterpaper]{article}
\usepackage[margin=1in,headheight=15pt,headsep=18pt,footskip=30pt]{geometry}
\usepackage[T1]{fontenc}
\usepackage[utf8]{inputenc}
\usepackage{newtxtext}
\usepackage{mathtools,amsthm}
\usepackage{newtxmath}
\usepackage{microtype}
\usepackage{enumitem}
\usepackage{needspace}
\usepackage[title]{appendix}
\usepackage{fancyhdr}
\usepackage{tikz}
\usetikzlibrary{arrows.meta}
\usepackage[font=small,labelfont=bf]{caption}
\usepackage{cite}
\usepackage{hyperref}
\usepackage{bookmark}

\definecolor{linkblue}{HTML}{185979}
\hypersetup{colorlinks=true,allcolors=linkblue,bookmarksnumbered=true}
\newcommand{\email}[1]{\mbox{\href{mailto:#1}{\nolinkurl{#1}}}}
\setlist[enumerate]{leftmargin=2em,label=(\arabic*),ref=\arabic*,itemsep=3pt,topsep=4pt}

\makeatletter
\renewcommand{\@maketitle}{%
  \begingroup\centering
  \hrule height 1.3pt
  \vspace{10pt}
  {\LARGE\bfseries \@title\par}
  \vspace{10pt}
  \hrule height .6pt
  \vspace{14pt}
  {\large \@author\par}
  \endgroup}
\makeatother

\numberwithin{equation}{section}
\newtheorem{theorem}{Theorem}[section]
\newtheorem{lemma}[theorem]{Lemma}
\newtheorem{proposition}[theorem]{Proposition}
\newtheorem{corollary}[theorem]{Corollary}
\theoremstyle{definition}
\newtheorem{definition}[theorem]{Definition}
\theoremstyle{remark}
\newtheorem{remark}[theorem]{Remark}

\newcounter{claim}
\newenvironment{claim}[1]{%
  \begin{list}{}{\setlength{\leftmargin}{1.5em}\setlength{\rightmargin}{1.5em}%
    \setlength{\topsep}{6pt}\setlength{\partopsep}{0pt}\setlength{\parsep}{0pt}}%
  \item\relax\refstepcounter{claim}\label{clm:#1}%
  \textbf{\hyperref[sec:#1]{Claim~\theclaim}.}\enspace\itshape\ignorespaces
}{\end{list}}
\newenvironment{restatement}{\par\noindent\itshape\ignorespaces}{\par}

\newcommand{\R}{\mathbb R}
\newcommand{\F}{\mathcal F}
\newcommand{\Fass}{\F_{\mathrm{ass}}}
\newcommand{\Fsep}{\F_{\mathrm{sep}}}
\newcommand{\HH}{\mathcal H}
\newcommand{\FlowApp}{\mathcal S}
\newcommand{\Proj}{\mathcal P}
\DeclareMathOperator{\Diff}{Diff}
\DeclareMathOperator{\diver}{div}
\DeclareMathOperator{\tr}{tr}
\DeclareMathOperator{\prox}{prox}
\newcommand{\eps}{\varepsilon}

\definecolor{volblue}{HTML}{205D85}
\definecolor{volred}{HTML}{AF481D}
\definecolor{volink}{HTML}{253847}
\definecolor{volsand}{HTML}{F9EBD0}

\title{Universal Approximation by Neural Flows\\with Separation Structure\thanks{This work was partially supported by the National Natural
Science Foundation of China under grant 12494543, the National Key R\&D
Program of China under grant 2024YFF0505501, and the Fundamental Research
Funds for the Central Universities.}}
\date{}
\author{Yongqiang Cai\thanks{%
  \raggedright School of Mathematical Sciences, Laboratory of Mathematics and Complex Systems, MOE,
  Beijing Key Laboratory of Consciousness Brain Computer Interface and Neuromodulation,
  Beijing Normal University, 100875 Beijing, China\\
  (\email{caiyq.math@bnu.edu.cn}).}
\qquad Xue-Cheng Tai\thanks{%
  \raggedright NORCE Norwegian Research Centre, Nyg\aa rdstangen, NO-5838, Bergen, Norway\\
  (\email{xtai@norceresearch.no}, \email{xuechengtai@gmail.com}).}}
\hypersetup{
  pdftitle={Universal Approximation by Neural Flows with Separation Structure},
  pdfauthor={Yongqiang Cai and Xue-Cheng Tai}
}

\begin{document}
\maketitle

\begin{abstract}
The choice of a fixed activation affects which maps a neural
network can approximate. To study this dependence, we consider
neural flows with a fixed locally Lipschitz nonlinear field and full
affine control. We show that in dimension at least two the flow maps
can approximate every orientation-preserving diffeomorphism uniformly
on compact sets if and only if the field has nonconstant weak divergence
and is not projective. In fact, constant weak divergence forces each
flow map to scale all volumes by the same factor, while for a projective field the image of any line segment
contained in the domain of a flow map is again a line segment.
For globally Lipschitz fields, the divergence condition alone suffices.
We extend this divergence criterion to a locally Lipschitz field
shared by all pixels of an image grid with at least two pixels.
It holds even when the affine controls are restricted to zero-padded
convolutions of odd kernel size at least three and a single shared bias.
Operator splitting relates the nonlinear field to the
activation through an implicit step. This allows us to study the flows
associated with layer normalization, softmax, and proximal maps of
image regularizers in variational models.
\end{abstract}

\section{Introduction}\label{sec:introduction}
In a neural network, the activation is often fixed while the affine
maps between layers are learned. For example, ReLU acts on each
coordinate separately. In an image feature map, layer normalization
mixes channels at a pixel, while the proximal map of total variation
can even couple neighboring pixels. We are interested in how the
choice of activation affects the approximation power of the network,
especially when the activation mixes coordinates.

To study this problem, we consider neural flows with separation
structure~\cite{chen2026neuralflow} of the form
\begin{equation}\label{eq:control-affine-model}
 \dot z=A(t)z+b(t)+\alpha(t)\psi(z),\qquad z(t)\in\R^d.
\end{equation}
Here the vector field $\psi$ is fixed, while the matrix $A(t)$, the
bias $b(t)$, and the scalar $\alpha(t)$ are independent piecewise
constant controls. Fixing these controls and a final time $T$
gives a flow map $z(0)\mapsto z(T)$ wherever the solution exists
up to time $T$.
Steering several initial states with the same controls is
known as simultaneous control~\cite{agrachev2020,agrachev2022,ruiz2023}.
For example, suppose that for any finite set of distinct initial
states and any choice of distinct targets, we can find a single
flow map that sends each initial state exactly to its prescribed target.
Cuchiero,~Larsson, and Teichmann~\cite{cuchiero2020} called this the
universal interpolation property (UIP), which is known in control
theory as exact controllability of finite
ensembles~\cite{agrachev2016,agrachev2020}.

In our approximation problem, a target map is given on a compact
set, and we seek a single flow map that brings every point close to
its prescribed image. Our goal is to determine when the flow maps
of \eqref{eq:control-affine-model} can approximate every
orientation-preserving diffeomorphism of $\R^d$ uniformly on compact
sets. We call this the universal approximation property (UAP).

The separation structure in \eqref{eq:control-affine-model} goes back to
the work of Tai, Liu, and Chan~\cite{tai2024potts} on PottsMGNet for
image segmentation. In fact, they started from the gradient flow of a
regularized Potts model and replaced the data term by an affine function
of the state, leaving the nonlinear term unchanged. To see how $\psi$
is related to the activation, let us apply operator
splitting~\cite{tai2024potts,tai2026transformers} to
\eqref{eq:control-affine-model} by taking an explicit step for the
affine part and an implicit step for $\psi$. Whenever the implicit step
is uniquely solvable, the two steps together give a network layer of
the form $\sigma(Wz+b)$, where $\sigma$ is the solution map of the
implicit step. For example, if we replace $\psi$ by the negative
subdifferential of a convex penalty and take a positive step size,
then $\sigma$ is a proximal map~\cite{combettes2020vi}.

\subsection{Our contributions}
It is known that for $d\ge2$, any nonaffine locally Lipschitz
field that acts on each coordinate separately gives the UAP under
full affine control~\cite{duan2025,chen2026neuralflow,cai2025}. However, simply
interchanging two outputs can destroy the UAP. For example, if
$\sigma$ is ReLU, then in two dimensions $(\sigma(x_1),\sigma(x_2))$
gives the UAP, but
$(\sigma(x_2),\sigma(x_1))$ does not~\cite[Example~2.7]{cai2025}.
The latter field has zero divergence almost everywhere, and our main
result explains why this rules out the UAP and identifies the only
other obstruction.
\begin{enumerate}
 \item \textbf{A criterion for a fixed nonlinearity.}
 For $d\ge2$ and a locally Lipschitz field $\psi$ on $\R^d$,
 we show in Theorem~\ref{s:full-affine} that the UAP fails if and
 only if $\psi$ has constant weak divergence or is a projective field
 $x\mapsto Ax+b+(a^\top x)x$. In the first case, each flow map scales
 volumes by the same factor. In the second, it maps every line
 segment in its domain to a line segment. For globally Lipschitz fields, it suffices to check whether
 the weak divergence is nonconstant. To our knowledge, this is the
 first necessary and sufficient condition for general locally Lipschitz
 fields that mix coordinates. The proof uses quadratic Taylor terms
 and Lie brackets to generate polynomial fields.

 \item \textbf{Convolutional controls.}
 The criterion simplifies when the same field $\psi_0$ acts
 separately at each of two or more pixels. Indeed, a nonzero
 projective quadratic term would make the output at one pixel
 depend on the input at another, so the shared field can be
 projective only if it is affine. Thus we need only check that the weak divergence
 of $\psi_0$ is nonconstant (Corollary~\ref{cor:channelwise}).
 This criterion still holds for a fixed number of channels with
 only zero-padded convolutions of odd kernel size $k\ge3$ and a
 single shared bias (Theorem~\ref{thm:conv-flow}).
 With periodic, replicated, or reflection padding, however, spatially
 constant images remain spatially constant, which rules out the UAP.

 \item \textbf{Activations that mix coordinates.}
 For layer normalization, we apply the criterion in the subspace of
 vectors with mean zero. For a proximal activation, smoothing the
 convex penalty by its Moreau envelope gives a single-valued field.
 For $d\ge2$, the resulting flow with full affine control achieves
 the UAP exactly when the proximal map is nonaffine
 (Proposition~\ref{prop:moreau-uap}). This criterion applies to
 scalar proximal activations, softmax, and the proximal maps of
 image regularizers with fixed weights, including total variation,
 nonlocal total variation, and sparsity penalties on discrete cosine
 transform (DCT) coefficients~\cite{tvmg2026}. Moreover, the implicit
 steps for the smoothed fields converge to the original activation
 as the smoothing parameter tends to zero.
\end{enumerate}
To our knowledge, these are the first UAP results for the flows
associated with layer normalization and the above proximal maps
that mix coordinates.

\subsection{Related work}
\textbf{Neural ODEs and simultaneous control.}
In neural ordinary differential equations (ODEs), network depth
plays the role of time~\cite{chen2018node}. To approximate a given
map, one can apply a terminal map to the final state~\cite{li2023dynamical}
or use extra dimensions and a linear readout~\cite{zhang2020ode}.
Another approach is to approximate the vector field first, as in the
study of invertible networks~\cite{ishikawa2023} and the approximation
of whole trajectories by semiautonomous neural ODEs~\cite{li2026universal}.
Using the flow map itself leads to a problem of simultaneous control.
For a finite set of initial states, one can group them into a single
state in a higher-dimensional space and apply classical control
theory~\cite{sussmann1972} to study ensemble controllability~\cite{agrachev2016,agrachev2020,grong2026}
and the UIP~\cite{cai2025,cheng2025,cuchiero2020}. On a compact set,
however, the error between interpolation points must also be
controlled. For example, Tabuada and
Gharesifard~\cite{tabuada2023} used monotonicity to control this error
for residual networks. Scagliotti~\cite{scagliotti2023} studied the
approximation of diffeomorphisms by systems linear in the controls,
while Elamvazhuthi et~al.~\cite{elamvazhuthi2023} studied approximation
on invariant manifolds. Our main theorem characterizes the UAP for the flow maps of
\eqref{eq:control-affine-model} without extra coordinates or a separate
output map.

\textbf{Residual networks.}
Compositions of flows have been used to study feedforward
networks~\cite{duan2024vanilla}, finite vocabularies of
maps~\cite{cai2024vocabulary}, and narrow networks~\cite{cai2023width,li2023width}.
For residual networks, a layer can be viewed as an explicit Euler
step for $\dot x=W(t)\sigma(A(t)x+b(t))$. Ruiz-Balet and
Zuazua~\cite{ruiz2023,ruizbalet2024control} used simultaneous control
of this system to study classification, approximation, and transport.
Related work treats interpolation with memory~\cite{ruizbalet2022interpolation}
or limited width~\cite{alvarezlopez2024interplay} and the turnpike
property of optimal controls~\cite{geshkovski2022turnpike}. In this
residual model, $A(t)$ and $b(t)$ enter the vector field through
$\sigma$. In \eqref{eq:control-affine-model}, however, the controls
enter linearly, and the activation arises from an implicit step for
the fixed field $\psi$ (Section~\ref{sec:discretization}).

\textbf{A fixed nonlinearity.}
Under full affine control, Duan and Cai~\cite{duan2025} proved the UAP
for ReLU, and Cai and Duan~\cite{cai2025} extended the result to
nonlinearities that act on each coordinate separately and gave a
complete answer in dimension one. For fields that mix coordinates,
Cai and Duan also gave a sufficient condition under additional
smoothness, integrability, and decay assumptions~\cite[Theorem~2.6]{cai2025},
which do not hold for the fields associated with softmax and layer
normalization.
In the affine-invariant setting of Cheng et~al.~\cite[Definition~2.5]{cheng2025},
one can change the input and output coordinates independently.
Here a change of coordinates by $B$ gives $B^{-1}\psi(Bx)$, so
the two changes are linked. Theorem~\ref{s:full-affine} gives a
necessary and sufficient condition under this restriction.

\textbf{Convolutional networks.}
Several authors have studied how kernel size, the number of channels,
and padding affect the approximation power of convolutional neural
networks~\cite{bao2023cnn,he2022cnn,hwangkang,li2025fcnn,zhou2020universality}.
For convolutional neural flows, Chen, He, and Tai~\cite[Theorem~5.1]{chen2026neuralflow}
proved a universal approximation theorem allowing linear input and
output maps and a variable number of channels. Here we keep both the
grid and the number of channels fixed and approximate maps on the
image space itself, using only zero-padded convolutions and a single
shared bias for the affine part.

\textbf{Network layers from variational models.}
In image processing, multigrid methods~\cite{he2019mgnet,he2023constrained}
and operator splitting~\cite{liu2024doublewell,liu2023splitting,tai2024potts,tai2025unet,tai2025newways}
have been used to construct and interpret neural networks. Examples
of activations obtained by splitting include the sigmoid-type
activations in PottsMGNet~\cite{tai2024potts}, the projections in the
analysis of transformers~\cite{tai2026transformers}, and the proximal
maps of image regularizers in variational neural networks~\cite{tvmg2026}.
In variational networks based on proximal gradient steps~\cite{kobler2017variational}
or gradient flows~\cite{effland2019optimal}, the learned filters enter
the nonlinear term. Here the energy fixes the nonlinear term, and we
study how this choice affects the approximation power of the flow
under affine control.

\textbf{Proximal activations.}
Many familiar activations, including ReLU, tanh, and the logistic
function with $1/2$ subtracted from its output, are proximal maps~\cite[Proposition~2.3]{combettes2020vi}.
Combettes and Pesquet related the limits of network iterations to
variational inequalities~\cite{combettes2020vi} and derived Lipschitz
bounds for networks with averaged activations~\cite{combettes2020}.
When turning an iterative algorithm into a network, Gregor and
LeCun~\cite{gregor2010learning} kept the soft-thresholding step in
LISTA, whereas Adler and \"Oktem~\cite{adler2018learned} replaced the
proximal maps in a primal-dual algorithm by learned operators.
In Section~\ref{sec:vnn-fields}, we keep the proximal map fixed
and use it to decide whether the associated continuous-time flow
achieves the UAP.

\subsection{Organization of the paper}\label{sec:organization}
In Section~\ref{sec:setting} we introduce the control families and
state our main theorem, which we prove in Section~\ref{sec:full-affine-proof}.
We then study convolutional controls in Section~\ref{sec:applications}
and apply our results to normalization and variational neural networks
in Section~\ref{sec:modules} before concluding in Section~\ref{sec:conclusion}.
To make the proofs easier to follow, we state some auxiliary results
as numbered claims and explain the main steps where each claim is used.
Since the details involve standard arguments or lengthy calculations,
we give the full proofs in Appendix~\ref{app:proofs}, where each claim
is restated with its original number and proved in a separate subsection.

\section{Neural flows and the characterization theorem}\label{sec:setting}

\subsection{Notation and definitions}\label{sec:preliminaries}
We use the Euclidean norm on vectors and the induced norm on matrices.
The vectors $e_i$ are the standard basis vectors, $\mathbf1_d$ is the
vector of ones, and $I_d$ is the identity matrix. The subscript $d$
is omitted when clear. We write $GL^+(d)$ for the real $d\times d$
matrices with positive determinant, $B_r(x)$ for the open ball of
radius $r$ centered at $x$, and $|E|$ for the Lebesgue measure of $E$.

Since the controls in \eqref{eq:control-affine-model} are piecewise
constant, the flow map is a composition of autonomous flow maps.
For a locally Lipschitz field $g:U_g\to\R^d$ on an open set
$U_g\subseteq\R^d$, let $\phi_g^t(x)=z(t)$, where
\begin{equation}
 \dot z=g(z),\qquad z(0)=x.
\end{equation}
Since a solution may leave $U_g$ or blow up in finite time, the flow map
$\phi_g^t$ is defined only for those $x$ whose trajectories exist in $U_g$
throughout the interval between $0$ and $t$.

\begin{definition}[Control families and flow compositions]\label{def:control-family}
A \emph{control family} $\F$ is a nonempty collection of locally Lipschitz vector
fields of the same dimension, possibly defined on different open sets.
Its finite flow compositions form the class
\begin{equation}
 \HH(\F)=\left\{
 \phi_{g_N}^{t_N}\circ\cdots\circ\phi_{g_1}^{t_1}:
 N\ge1,\ g_j\in\F,\ t_j\ge0
 \right\}.
\end{equation}
We call a composition \emph{admissible on a compact set $K$} if,
for all initial points in some neighborhood of $K$, the first flow
is defined and each subsequent flow is defined at the preceding output.
\end{definition}

Let $\F_0=\{x\mapsto Ax+b:A\in\R^{d\times d},\ b\in\R^d\}$ be the
family of all affine fields. For a fixed locally Lipschitz field
$\psi:\R^d\to\R^d$, we consider the associated affine control
family~\cite{cai2025} and the family corresponding to the separation
structure in \eqref{eq:control-affine-model}~\cite{chen2026neuralflow},
\begin{equation}
 \Fass(\psi)=\F_0\cup\{\psi,-\psi\},\qquad
 \Fsep(\psi)=\operatorname{span}_{\R}\Fass(\psi)
 =\{v+\alpha\psi:v\in\F_0,\ \alpha\in\R\}.
\end{equation}
On each time interval, $\Fass(\psi)$ allows either an affine field
or $\pm\psi$, whereas $\Fsep(\psi)$ allows both at the same time. Thus $\HH(\Fsep(\psi))$
consists of the flow maps of \eqref{eq:control-affine-model} with no
restriction on the signs or sizes of $A,b,\alpha$. If $\psi$ is defined
only on an open set $U$, we require the trajectories to stay in $U$
whenever we use $\psi$, but for a purely affine step we may use
all of $\R^d$.

\begin{definition}[Universal approximation]\label{def:uap}
Let $\Diff^+(\R^d)$ denote the global $C^1$ diffeomorphisms
$\Psi:\R^d\to\R^d$ with Jacobian determinant $\det D\Psi(x)>0$
everywhere. We say that $\F$ \emph{achieves the universal approximation property}
(UAP) if, for every compact $K\subset\R^d$, every $\Psi\in\Diff^+(\R^d)$,
and every $\varepsilon>0$, there is a $\Phi\in\HH(\F)$ admissible on $K$
such that
\begin{equation}
 \|\Phi-\Psi\|_{C(K)}
 =\sup_{x\in K}\|\Phi(x)-\Psi(x)\|<\varepsilon.
\end{equation}
\end{definition}

The next result reduces the UAP to the approximation of flows of polynomial fields.

\begin{proposition}[Dense control families achieve the UAP]\label{prop:dense-family-uap}
Let $d\ge1$ and let $\F$ be a control family whose fields are all
defined on $\R^d$. Suppose that for every continuous field $g:\R^d\to\R^d$, compact
$K\subset\R^d$, and $\eta>0$, there is a $v\in\F$ such that
\begin{equation}\label{eq:field-density}
 \sup_{x\in K}\|v(x)-g(x)\|<\eta.
\end{equation}
Then $\F$ achieves the UAP. In particular, the family of all polynomial
fields achieves the UAP.
\end{proposition}

Using standard ODE estimates, we can extend the result of Duan and
Cai~\cite[Proposition~3]{duan2025}
to local flows. Indeed, their result applies to smooth fields with
compact support, which satisfy \eqref{eq:field-density} and have
global flows. Each such field can be approximated by fields in $\F$
on a compact neighborhood of the relevant trajectories. By continuous
dependence, the new trajectories stay in this neighborhood for a
sufficiently close approximation, and the flows converge uniformly,
as do their finite compositions~\cite[Lemma~7]{duan2024vanilla}.

For coordinate-separable fields, the following criterion is
known~\cite[Theorem~2.6 and Section~3.3.1]{cai2025}.
\begin{proposition}[Coordinate-separable fields]\label{lem:known-coordinate-uap}
Let $d\ge1$ and let $\psi:\R^d\to\R^d$ be locally Lipschitz with
\begin{equation}
 \psi(x)=(\psi_1(x_1),\ldots,\psi_d(x_d)),
\end{equation}
where the functions $\psi_i:\R\to\R$ need not be the same.
For $d\ge2$, $\Fass(\psi)$ achieves the UAP if and only if at least
one $\psi_i$ is nonaffine, whereas for $d=1$ it achieves the UAP if and only
if $\psi$ is not of the form $ax^2+bx+c$ with $a,b,c\in\R$.
\end{proposition}

\subsection{Weak divergence, projectivity, and the characterization}\label{sec:main-results}
When $\psi$ mixes coordinates, nonaffinity alone no longer suffices.
To state our criterion, we first describe two restrictions on flow
maps, one involving volumes and the other line segments.

\begin{definition}[Weak divergence]\label{def:weak-divergence}
For a locally Lipschitz field $\psi:\R^d\to\R^d$, the \emph{weak divergence}
$q=\diver_w\psi\in L^\infty_{\rm loc}(\R^d)$ is determined by
\begin{equation}\label{eq:weak-divergence}
 \int_{\R^d}q(x)\varphi(x)\,\mathrm dx
 =-\int_{\R^d}\psi(x)\cdot\nabla\varphi(x)\,\mathrm dx,
 \qquad \varphi\in C_c^\infty(\R^d),
\end{equation}
where $C_c^\infty(\R^d)$ denotes the smooth, compactly supported functions.
We say that $q$ is constant if $q=\theta$ almost everywhere for some
$\theta\in\R$.
\end{definition}

The weak divergence exists since a locally Lipschitz field has
weak derivatives in $L^\infty_{\rm loc}$, and it equals $\tr D\psi$
almost everywhere. On an open set $U$, we use \eqref{eq:weak-divergence}
with integrals over $U$ and $\varphi\in C_c^\infty(U)$.
For a smooth field, the divergence gives the local relative rate of
change of volume. If the weak divergence is constant, the flow
at a given time scales all volumes in its domain by the same factor
(Claim~\ref{clm:volume}).

To describe the second restriction, we introduce the following class of fields.

\begin{subequations}
\begin{definition}[Projective fields]\label{def:projective-field}
A \emph{projective field} is a vector field in the class
\begin{equation}\label{eq:projective-class}
 \Proj=\{x\mapsto Ax+b+(a^\top x)x:
 A\in\R^{d\times d},\ a,b\in\R^d\}.
\end{equation}
We call a homogeneous quadratic field \emph{radial} if it has the form
$x\mapsto(a^\top x)x$ for a fixed $a\in\R^d$.
\end{definition}

The flow maps of projective fields are linear-fractional
(Lemma~\ref{lem:projective}) and map each line segment in their
domain to a line segment. The following theorem shows that constant
weak divergence and projectivity are the only two obstructions
under full affine control for $d\ge2$.

\begin{theorem}[Characterization of the UAP]\label{s:full-affine}
Let $d\ge2$ and let $\psi:\R^d\to\R^d$.
For either $\F=\Fass(\psi)$ or $\F=\Fsep(\psi)$, the following statements hold.
\begin{enumerate}
 \item\label{item:full-affine-global} If $\psi$ is globally Lipschitz, then
       $\F$ achieves the UAP if and only if $\diver_w\psi$ is nonconstant.
 \item\label{item:full-affine-local} If $\psi$ is locally Lipschitz on $\R^d$,
       then $\F$ achieves the UAP if and only if $\psi\notin\Proj$ and
       $\diver_w\psi$ is nonconstant.
\end{enumerate}
\end{theorem}

The divergence condition has an equivalent formulation that involves
no weak derivatives of $\psi$.
By \eqref{eq:weak-divergence}, $\diver_w\psi$ is nonconstant if and only
if there exists $\varphi\in C_c^\infty(\R^d)$ such that
\begin{equation}\label{eq:nonconstant-divergence-test}
 \int_{\R^d}\varphi(x)\,\mathrm dx=0
 \qquad\text{and}\qquad
 \int_{\R^d}\psi(x)\cdot\nabla\varphi(x)\,\mathrm dx\ne0.
\end{equation}
\end{subequations}

The two conditions in part~\ref{item:full-affine-local} are
independent. For example, $x_1^2e_2$ is nonprojective but has zero
divergence, whereas
$x_1x$ is projective and has divergence $(d+1)x_1$. For a quadratic field
$\psi(x)=Q(x)+Ax+b$ with $Q$ homogeneous quadratic, the criterion
requires $Q$ to be nonradial and $\diver Q\not\equiv0$. For polynomial
fields of degree at least three, such as $x_1^3e_1$, only the divergence
condition needs to be checked.

Although Theorem~\ref{s:full-affine} concerns only the approximation of
orientation-preserving diffeomorphisms, its sufficient conditions also
allow us to approximate general continuous maps. For $d\ge2$ and compact $K\subset\R^d$, the flow maps in $\HH(\F)$
admissible on $K$ are dense in $C(K,\R^d)$ in the $L^p(K)$ norm,
$1\le p<\infty$, by the argument of Duan and Cai~\cite{duan2025}. Indeed, extend the target continuously to a closed
ball containing $K$ in its interior and apply the density theorem
of Brenier and Gangbo~\cite{breniergangbo} on the open ball. On a
smaller closed ball still containing $K$, the resulting
orientation-preserving diffeomorphisms extend to global
ones~\cite[Theorem~B]{palais1960}, so the UAP applies.
With extra coordinates the approximation can even be uniform.
For compact $K\subset\R^n$ and $d\ge n+m$, the maps
$x\mapsto\pi\Phi(x,0)$ are dense in $C(K,\R^m)$, where
$\Phi\in\HH(\F)$ is admissible on $K\times\{0\}$ and $\pi$ selects
the last $m$ coordinates. Indeed, we can first approximate the target by
a polynomial map $P$ and then use the UAP to approximate the shear
$(x,w,y)\mapsto(x,w,y+P(x))$, where $y\in\R^m$ and
$w\in\R^{d-n-m}$ is omitted if $d=n+m$.

Furthermore, the sufficient conditions in Theorem~\ref{s:full-affine}
still give the UAP if we add a fixed drift to \eqref{eq:control-affine-model} and consider the system
\begin{equation}\label{eq:drift-system}
 \dot z=h(z)+A(t)z+b(t)+\alpha(t)\psi(z),
\end{equation}
where $h:\R^d\to\R^d$ is any fixed locally Lipschitz drift.
Since the controls are unbounded, we can make the effect of $h$
arbitrarily small by multiplying $v\in\Fsep(\psi)$ by $\lambda>0$
and dividing the duration of the step by $\lambda$. Indeed, as
in~\cite[proof of Theorem~8]{agrachev2010}, we obtain
\begin{equation}\label{eq:drift-time-rescaling}
 \phi_{h+\lambda v}^{t/\lambda}
 =\phi_{v+\lambda^{-1}h}^{t}
 \longrightarrow\phi_v^t\qquad(\lambda\to\infty).
\end{equation}
By continuous dependence, the convergence is uniform on compact sets
on which $\phi_v^t$ is admissible. Thus the flow maps of
\eqref{eq:control-affine-model} can be approximated by those of
\eqref{eq:drift-system}, one step at a time.

\section{Proof of the characterization}\label{sec:full-affine-proof}\label{sec:general-proof}

In this section we prove our main result, Theorem~\ref{s:full-affine}.

\subsection{Preliminaries}\label{sec:proof-preliminaries}\label{sec:flow-approximation}

Although $\psi$ in Theorem~\ref{s:full-affine} need only be locally
Lipschitz, standard mollification allows us to prove sufficiency
by considering smooth fields. We recall the properties needed below.

\begin{lemma}[Mollification properties]\label{lem:mollifier}
Let $\psi:\R^d\to\R^d$ be locally Lipschitz and let
$\rho\in C_c^\infty(\R^d)$ be nonnegative with
$\int_{\R^d}\rho(x)\,\mathrm dx=1$. For $\varepsilon>0$, set
\begin{equation}\label{eq:smoothing-definition}
 \rho_\varepsilon(y)=\varepsilon^{-d}\rho(y/\varepsilon),\qquad
 \psi_\varepsilon(x)=(\rho_\varepsilon*\psi)(x)
 =\int_{\R^d}\rho_\varepsilon(y)\psi(x-y)\,\mathrm dy.
\end{equation}
Then $\psi_\varepsilon$ is smooth, $\psi_\varepsilon\to\psi$ uniformly
on compact sets as $\varepsilon\to 0^+$, and
$\diver\psi_\varepsilon=\rho_\varepsilon*(\diver_w\psi)$.
If $\diver_w\psi$ is nonconstant, then so is $\diver\psi_\varepsilon$
for all sufficiently small $\varepsilon>0$. If $\psi$ is globally
$L$-Lipschitz, then so is $\psi_\varepsilon$.
\end{lemma}
\begin{proof}
These are standard properties of mollification
\cite[Section~5.3.1 and Appendix~C.5]{evans2010pde}.
To see why the divergence remains nonconstant, let us take a test
function $\varphi$ as in \eqref{eq:nonconstant-divergence-test} and
use the uniform convergence of $\psi_\varepsilon$ to $\psi$ on the
support of $\varphi$ to obtain
\begin{equation}\label{eq:mollified-divergence-test}
 \int_{\R^d}\psi_\varepsilon(x)\cdot\nabla\varphi(x)\,\mathrm dx
 \longrightarrow
 \int_{\R^d}\psi(x)\cdot\nabla\varphi(x)\,\mathrm dx\ne0.
\end{equation}
Thus the same test function works for all sufficiently small $\varepsilon$.
\end{proof}

Although $\psi_\varepsilon$ need not belong to $\Fass(\psi)$,
it suffices to approximate its flow maps. This motivates the following
definition.

\begin{definition}[Approximation of flows]\label{def:flow-approximation}
A locally Lipschitz field $g$ belongs to $\FlowApp(\F)$ if,
for every $t\ge0$ and compact set $K$ on which $\phi_g^t$ is
admissible, $\phi_g^t$ can be approximated uniformly on $K$ by
maps in $\HH(\F)$ admissible on $K$.
\end{definition}

It follows that any finite admissible composition of such flows
can also be approximated.
Indeed, uniform continuity on compact neighborhoods of the successive
input sets allows us to control the final error by choosing the
accuracy at each step~\cite[Lemma~7]{duan2024vanilla}. Thus
$\FlowApp(\FlowApp(\F))=\FlowApp(\F)$, since each such composition
can in turn be approximated by maps in $\HH(\F)$ and the reverse
inclusion follows by taking one step.

The following lemma summarizes the techniques used by Cai and
Duan~\cite{cai2025} to approximate flows. We include the details
needed for local flows.

\begin{lemma}[Flow approximation and transfer of the UAP]\label{lem:closure}
Let $\F$ be a control family in dimension $d\ge1$.
In this lemma, $S=\{g\in\FlowApp(\F):\operatorname{dom}g=\R^d\}$.
\begin{enumerate}
 \item\label{item:closure-sums} Every member of $\F$ defined on $\R^d$ belongs to
       $S$, and $S$ is closed under finite nonnegative linear combinations.
 \item\label{item:closure-brackets} If $u$ and $v$ are smooth and $\pm u,\pm v\in S$,
       then $\pm[u,v]\in S$, where $[u,v]=Dv\,u-Du\,v$ is the Lie bracket of $u$ and
       $v$.
 \item\label{item:closure-affine} If $\F\supseteq\F_0$ and $g\in S$, then
       $B^{-1}g(B\cdot+b)\in S$ for every $B\in GL^+(d)$ and $b\in\R^d$, and the
       mollification $g_\varepsilon\in S$ for every $\varepsilon>0$.
 \item\label{item:closure-limit} If $g_n\in S$ converge uniformly on every compact
       subset of $\R^d$ to a locally Lipschitz field $g$, then $g\in S$.
 \item\label{item:closure-transfer} If a control family $\mathcal G\subset S$
       achieves the UAP, then so does $\F$.
\end{enumerate}
\end{lemma}
\begin{proof}
To prove (\ref{item:closure-sums}) and (\ref{item:closure-brackets}), let us first see how to approximate one step
of length $h$~\cite[Lemma~3.2 and Proposition~3.3]{cai2025}.
For $u,v\in S$ and $a,b\ge0$, if we follow $u$ for time $ah$ and
then $v$ for time $bh$, we obtain $x+h(au+bv)(x)+O(h^2)$, which
approximates $\phi_{au+bv}^h(x)$ with error $O(h^2)$.
To obtain the Lie bracket, we cancel the first-order terms by
following $u,v,-u,-v$ in this order for time $\tau$ each.
A Taylor expansion gives $x+\tau^2[u,v](x)+O(\tau^3)$, so by taking
$\tau=\sqrt h$ we approximate $\phi_{[u,v]}^h$ with error
$O(h^{3/2})$. Interchanging $u$ and $v$ gives the opposite sign.

To pass from one step to time $t$, take $h=t/n$ and fix a compact
neighborhood of the target trajectories. The one-step estimates are
uniform on this neighborhood. Until the first exit, each step adds
an error of at most $Ch^{3/2}$ and the target flow amplifies earlier
errors by at most $e^{Lh}$, where $L$ is a Lipschitz constant for
the target field. Thus the accumulated error after at most $n$ steps
is bounded by $Cne^{Lt}h^{3/2}$, which tends to zero. Since the target
trajectories stay a positive distance from the boundary and each
substep moves points by $O(\sqrt h)$ at most, no exit occurs for
large $n$. For fixed $n$ we can then approximate the finitely many
factors by members of $\HH(\F)$ as explained above.

For (\ref{item:closure-affine}), since $\det B>0$, the affine map $T(x)=Bx+b$ and
its inverse $T^{-1}$ both belong to $\HH(\F_0)$~\cite[Lemma~1]{duan2025}.
A change of variables gives
\begin{equation}\label{eq:affine-flow-conjugation}
 \phi_{B^{-1}g(B\cdot+b)}^t=T^{-1}\circ\phi_g^t\circ T.
\end{equation}
Since $g\in S$, we can approximate the middle factor and thus obtain
$B^{-1}g(B\cdot+b)\in S$. In particular, all translates of $g$ belong to $S$. The Riemann
sums for \eqref{eq:smoothing-definition} are finite nonnegative
combinations of such translates, hence belong to $S$ by (\ref{item:closure-sums}).
Since the integrand is uniformly continuous on
$K\times\operatorname{supp}\rho_\varepsilon$ for any compact $K$,
the sums converge locally uniformly to $g_\varepsilon$. The result
now follows from (\ref{item:closure-limit}), which we prove next.

To prove (\ref{item:closure-limit}), suppose that $\phi_g^t$ is admissible on $K$ and
choose a compact neighborhood $\Omega$ of the trajectories from $K$
up to time $t$. If $L$ is a Lipschitz constant for $g$ on $\Omega$,
then until the first exit from $\Omega$, Gronwall's inequality gives
\begin{equation}\label{eq:flow-stability-estimate}
 \sup_{x\in K}\|\phi_{g_n}^s(x)-\phi_g^s(x)\|
 \le s e^{Ls}\|g_n-g\|_{C(\Omega)},\qquad 0\le s\le t.
\end{equation}
For large $n$, the right-hand side is smaller than the distance of
the target trajectories from the boundary of $\Omega$, so no exit
occurs. We can now approximate $\phi_g^t$ by $\phi_{g_n}^t$ and then
use $g_n\in S$ to approximate $\phi_{g_n}^t$ by maps in $\HH(\F)$.

For (\ref{item:closure-transfer}), the inclusion $\mathcal G\subset S$ means that we can
approximate each flow of $\mathcal G$ by maps in $\HH(\F)$.
By the observation after Definition~\ref{def:flow-approximation}, we can
therefore approximate
each admissible composition in $\HH(\mathcal G)$ as well, so the
UAP for $\mathcal G$ implies the UAP for $\F$.
\end{proof}

\subsection{Necessity of the two conditions}
We first extend the argument for divergence-free fields
in~\cite[Lemma~3.6]{cai2025} to fields with constant weak divergence.

\begin{lemma}[The volume obstruction to the UAP]\label{lem:weak-volume}\label{lem:volume}
Let $d\ge2$. If each field $\psi$ in a control family $\F$ is locally
Lipschitz with constant weak divergence $\theta_\psi$, then $\F$ does
not achieve the UAP. In particular, $\Fass(\psi)$ does not achieve the
UAP if $\diver_w\psi$ is constant.
\end{lemma}
\begin{proof}
To see why the UAP fails, we examine how a flow changes the volume of
a domain. If $\psi$ is smooth and globally Lipschitz with $\diver\psi=\theta$
and $D$ is an open ball, then the classical Liouville formula and
a change of variables
\cite[Lemma~8.8 and its proof]{teschl2012} give
$\det D\phi_\psi^t(x)=e^{\theta t}$ and
$|\phi_\psi^t(D)|=e^{\theta t}|D|$.
To pass to locally Lipschitz fields by mollification
(Lemma~\ref{lem:mollifier}), we use the volume convergence in the following claim.

\begin{claim}{volume}
Let $\psi$ be locally Lipschitz with $\diver_w\psi=\theta$. For $t\ge0$,
$|\phi_\psi^t(D)|=e^{\theta t}|D|$ for every bounded Borel set $D$
whose closure lies in the domain of $\phi_\psi^t$.
Moreover, for an open ball $D$, we have $|G_n(D)|\to|G(D)|$ if
$G_n$ and $G$ are homeomorphisms from neighborhoods of $\overline D$
onto open sets,
$G_n\to G$ uniformly on $\overline D$, and $G$ is locally Lipschitz.
\end{claim}

Indeed, $G^{-1}\circ G_n$ tends uniformly to the identity, so its
image of $D$ lies between slightly smaller and larger concentric balls.
Applying $G$ gives the limit since $|G(\partial D)|=0$.

Now take two disjoint open balls of the same radius, say $D_1=B_r(0)$
and $D_2=B_r(ae_1)$ with $a>2r$. By Claim~\ref{clm:volume}, each
step of a flow composition multiplies both volumes by the same
factor, so every $\Phi\in\HH(\F)$ admissible on
$K=\overline D_1\cup\overline D_2$ satisfies
\begin{equation}\label{eq:equal-image-volumes}
 |\Phi(D_1)|=|\Phi(D_2)|.
\end{equation}
Since these compositions are homeomorphisms, the second part of
Claim~\ref{clm:volume} gives the same equality for any diffeomorphism
we can approximate uniformly on $K$. Thus, to rule out the UAP, we
need only find a diffeomorphism that expands one ball more than the other.

For example, the orientation-preserving diffeomorphism
$\Psi(x)=(x_1+x_1^3,x_2,\ldots,x_d)$ expands $D_2$ more than $D_1$.
Indeed, $\det D\Psi(x)=1+3x_1^2$ and $D_2=D_1+ae_1$, so
\begin{equation}\label{eq:unequal-image-volumes}
 \begin{aligned}
 |\Psi(D_2)|-|\Psi(D_1)|
 &=\int_{D_1}3\bigl((x_1+a)^2-x_1^2\bigr)\,\mathrm dx\\
 &=6a\int_{D_1}x_1\,\mathrm dx+3a^2|D_1|=3a^2|D_1|>0,
 \end{aligned}
\end{equation}
where the integral of $x_1$ vanishes by symmetry. Thus we cannot
approximate $\Psi$ uniformly on $K$, which rules out the UAP.
In particular, if $\diver_w\psi=\theta$, the fields $Ax+b$ and $\pm\psi$
in $\Fass(\psi)$ have constant weak divergences $\tr A$ and $\pm\theta$.
\end{proof}

For the second obstruction, we consider the image of a line segment.

\begin{lemma}[The projective obstruction to the UAP]\label{lem:projective}
If $d\ge2$ and $\psi\in\Proj$, then $\Fass(\psi)$ does not achieve the UAP.
\end{lemma}
\begin{proof}
For $g(x)=Ax+b+(a^\top x)x\in\Proj$, the equation $\dot x=g(x)$
is a projective Riccati equation~\cite{riccati2017}.
By linearizing this equation in homogeneous coordinates
\cite[Section~II]{turbiner1999superposition}, we can compute its
flow exactly and obtain the following claim.

\begin{claim}{projective-flow}
For $t\ge0$, the flow map of $g$ on its domain is
\begin{equation}\label{eq:projective-flow}
 \phi_g^t(x)=\frac{B_tx+c_t}{r_t^\top x+s_t},\qquad
 e^{tM}=\begin{pmatrix}B_t&c_t\\r_t^\top&s_t\end{pmatrix},
 \qquad M=\begin{pmatrix}A&b\\-a^\top&0\end{pmatrix}.
\end{equation}
\end{claim}
Here $B_t\in\R^{d\times d}$, $c_t,r_t\in\R^d$, and $s_t\in\R$ are the blocks
of $e^{tM}$, and the denominator is nonzero on the flow domain.
It is clear from \eqref{eq:projective-flow} that $\phi_g^t$ is a
linear-fractional map, and it is easy to check that the composition
of two such maps is again linear-fractional. Thus, if $\psi\in\Proj$,
every map in $\HH(\Fass(\psi))$ is linear-fractional on its domain.
If the entire segment $[x,y]$ lies in this domain, the denominator
has the same sign at $x$ and $y$. Thus each convex combination of
$x$ and $y$ is mapped to a convex combination of their images.
By continuity, the image of $[x,y]$ is the whole segment joining
the images of $x$ and $y$.

For example, the orientation-preserving diffeomorphism
$\Psi(x)=(x_1,x_2+x_1^2,x_3,\ldots,x_d)$ cannot be approximated
locally uniformly by linear-fractional maps. In fact, the approximation
fails even if we restrict the input to the segment
$K=\{\ell e_1:-1\le\ell\le1\}$ and consider only the second output coordinate.
Indeed, the second coordinate of $\Psi$ on $K$ is
$\varphi(\ell)=(\Psi(\ell e_1))_2=\ell^2$, whereas that of a
linear-fractional map defined on $K$ has the form
$(u\ell+v)/(w\ell+z)$ with nonzero denominator on $[-1,1]$.
Every such function is monotone, while
$\varphi$ takes the values $1,0,1$ at $-1,0,1$, respectively, so
the uniform error is at least $1/2$.
\end{proof}

\subsection{Generating polynomial fields from one nonlinearity}\label{sec:sufficiency-lemmas}\label{sec:polynomial-generation}

To prove sufficiency, we start with the quadratic Taylor term of
$\psi$, since we already have all affine fields. The next lemma shows
how to approximate its flow and relates its divergence to that of $\psi$.

\begin{lemma}[Approximating the quadratic Taylor term]\label{lem:jet}
Let $d\ge1$, let $\psi:U\to\R^d$ be locally Lipschitz on an open set $U$,
and suppose that $\psi$ is $C^2$ near $b\in U$.
Using the symmetric bilinear second derivative
$D^2\psi(b):\R^d\times\R^d\to\R^d$, define the quadratic field
$Q_b:\R^d\to\R^d$ by
\begin{equation}
	\label{eq:def_Qb}
 Q_b(x)=\frac12D^2\psi(b)(x,x).
\end{equation}
Then we have $Q_b\in\FlowApp(\Fass(\psi))$ and
\begin{equation}\label{eq:jet-div}
 \diver Q_b(x)=D(\diver \psi)(b)x
 =\nabla(\diver \psi)(b)^\top x.
\end{equation}
\end{lemma}
\begin{proof}
We first verify \eqref{eq:jet-div} from the definition of $Q_b$.
In fact, its $k$th component is
\begin{equation}
 (Q_b(x))_k
 =\frac12x^\top\nabla^2\psi_k(b)x
 =\frac12\sum_{i,j=1}^d\partial_i\partial_j \psi_k(b)x_ix_j.
\end{equation}
Differentiating with respect to $x_k$ and summing over $k$, we obtain
\begin{equation}
 \diver Q_b(x)
 =\frac12\sum_{k,i,j}\partial_i\partial_j\psi_k(b)(\delta_{ki}x_j+x_i\delta_{kj})
 =\sum_{k,j}\partial_j\partial_k\psi_k(b)x_j
 =D(\diver\psi)(b)x.
\end{equation}
Here we used the symmetry of the mixed derivatives in the second equality.

To approximate the flow of $Q_b$ by $\Fass(\psi)$, we use a finite
difference and the closure properties in Lemma~\ref{lem:closure}.
Fix a compact set on which $\phi_{Q_b}^t$ is admissible and let $K$
be a compact neighborhood of the corresponding trajectories.
For $x\in K$, let us set $f(s)=\psi(b+sx)$ near $s=0$ and
isolate $Q_b(x)=\tfrac12 f''(0)$ by taking the second divided
difference
\begin{equation}
 G_\delta(x)
 =\frac{f(2\delta)-2f(\delta)+f(0)}{2\delta^2}
 =\frac{\psi(b+2\delta x)-2\psi(b+\delta x)+\psi(b)}{2\delta^2}.
\end{equation}
Since $\psi$ is $C^2$ near $b$, $G_\delta$ converges uniformly to $Q_b$
on $K$ as $\delta\to 0^+$. By \eqref{eq:flow-stability-estimate},
it therefore suffices to approximate the flow of $G_\delta$ for each
sufficiently small $\delta>0$.
For this purpose, it is convenient to write
$G_\delta=(h_{2\delta}-h_\delta)/\delta+\psi(b)/(2\delta^2)$, where
$h_\lambda(x)=\lambda^{-1}\psi(b+\lambda x)$.
The last term in $G_\delta$ is a constant field whose flow is
simply a translation, so it suffices to realize the flows of
$h_{2\delta}$ and $-h_\delta$.
To this end, we use the orientation-preserving affine map
$T_\lambda(x)=b+\lambda x$ to write, as in
\eqref{eq:affine-flow-conjugation},
$\phi_{\pm h_\lambda}^s=T_\lambda^{-1}\circ\phi_{\pm\psi}^s\circ T_\lambda$,
where both affine maps belong to $\HH(\F_0)$. Since
$T_\lambda(K)\subset U$ for $\lambda=\delta,2\delta$ and small $\delta$,
we can now combine these flows in sufficiently short steps as in
Lemma~\ref{lem:closure}(\ref{item:closure-sums}) to approximate the flow of $G_\delta$.
\end{proof}

As we show next, we can generate all polynomial fields from two
such quadratic terms, possibly taken at different points, one
with nonzero divergence and the other nonradial.

\begin{lemma}[Generation of polynomial vector fields]\label{lem:quadratic}\label{lem:all-polynomials}
Let $d\ge2$, suppose $\F\supseteq\F_0$, and let $Q_1$ and $Q_2$ be homogeneous
quadratic fields on $\R^d$ such that
$\diver Q_1\not\equiv0$
and
$Q_2 \notin \mathcal P$.
If $\pm Q_1,\pm Q_2\in\FlowApp(\F)$, then
every polynomial vector field belongs to $\FlowApp(\F)$.
\end{lemma}
\begin{proof}
We will prove the lemma by computing Lie brackets. By Lemma~\ref{lem:closure}(\ref{item:closure-brackets}),
if $u,v$ are smooth fields on $\R^d$ and $\pm u,\pm v\in\FlowApp(\F)$,
then $\pm[u,v]\in\FlowApp(\F)$. Moreover, it follows from the Lie bracket
computations in \cite{cuchiero2020,cai2025} that if all affine fields and
$\pm x_1^2e_1$ belong to $\FlowApp(\F)$, then so does every polynomial
vector field. Therefore, we only need to show that $\pm x_1^2e_1\in\FlowApp(\F)$.

To show that $\pm x_1^2e_1\in\FlowApp(\F)$, we use the classical
decomposition of homogeneous quadratic fields in the Lie algebra of
polynomial vector fields \cite{lecomte1999,boniver2001}. More precisely,
we express $x_1^2e_1$ in terms of the radial field $R_1(x)=x_1x$ with
nonzero divergence and the divergence-free shear fields $S_k(x)=x_1^2e_k$,
$k=2,\ldots,d$, as follows.
\begin{equation}\label{eq:quadratic-coordinate-generator}
 x_1^2e_1=x_1x-\sum_{k=2}^d x_1x_ke_k
 =\frac{1}{d+1}\left(2R_1-\sum_{k=2}^d[x_ke_1,S_k]\right).
\end{equation}
Here we have used the identity
$[x_ke_1,S_k]=2x_1x_ke_k-x_1^2e_1$ for $k=2,\ldots,d$,
where each $x_ke_1$ is a linear field in $\F_0\subseteq\F$.
To see how $Q_1$ gives $R_1$, let $R(x)=(\diver Q_1(x))x$. By homogeneity,
summing $[x_ie_j,[x_je_i,Q_1]]$ over $i,j$ gives $(3d+2)Q_1-2R$.
Since $\diver Q_1(x)=a^\top x$ with some $a_j\ne0$, one more bracket
gives $[x_1e_j,R]=a_jR_1$.
On the other hand, since $Q_2$ is nonradial, $p$ and $Q_2(p)$
are linearly independent for some $p$. For each $k\ge2$, we can choose
coordinates and the sign of $Q_2$ so that $Q_2(e_1)=e_k$.
Taking $B_\varepsilon=\operatorname{diag}(1,\varepsilon,\ldots,\varepsilon)$
gives $\varepsilon B_\varepsilon^{-1}Q_2(B_\varepsilon x)\to S_k(x)$
as $\varepsilon\to 0^+$. This leads to the following claims.
\begin{claim}{quadratic-radial}
If
$\pm Q_1\in\FlowApp(\F)$, then $\pm R_1\in\FlowApp(\F)$.
\end{claim}
\begin{claim}{quadratic-shear}
If
$\pm Q_2\in\FlowApp(\F)$, then $\pm S_k\in\FlowApp(\F)$
for $k=2,\ldots,d$.
\end{claim}
Combining these two claims with \eqref{eq:quadratic-coordinate-generator}
and Lemma~\ref{lem:closure} gives $\pm x_1^2e_1\in\FlowApp(\F)$, as desired.
\end{proof}

\subsection{Proof of Theorem~\ref{s:full-affine}}
\label{sec:polynomial-targets}

We now use Lemma~\ref{lem:jet} to find the two quadratic fields
needed in Lemma~\ref{lem:quadratic}.

\begin{proof}[Proof of Theorem~\ref{s:full-affine}]
We only need to prove the second statement, since a globally
Lipschitz projective field is affine and hence has constant divergence.
Moreover, since $\Fass(\psi)$ contains both signs of each of its fields,
Lemma~\ref{lem:closure}(\ref{item:closure-sums}) and
$\Fsep(\psi)=\operatorname{span}_{\R}\Fass(\psi)$ give
$\FlowApp(\Fass(\psi))=\FlowApp(\Fsep(\psi))$, so it suffices to
consider $\Fass(\psi)$.

For this family, necessity follows directly from
Lemmas~\ref{lem:volume} and~\ref{lem:projective}.
To prove sufficiency, suppose that $\psi\notin\Proj$ and
$\diver_w\psi$ is nonconstant.
By Proposition~\ref{prop:dense-family-uap} and Lemma~\ref{lem:closure}(\ref{item:closure-transfer}),
it suffices to approximate the flows of all polynomial fields.
By Lemma~\ref{lem:quadratic}, we therefore only need to find two
homogeneous quadratic fields $Q_1,Q_2$ with
$\pm Q_1,\pm Q_2\in\FlowApp(\Fass(\psi))$ such that
$\diver Q_1\not\equiv0$ and $Q_2$ is nonradial.

To find $Q_1$ and $Q_2$, we may assume without loss of generality
that $\psi$ is smooth.
Indeed, by Lemma~\ref{lem:mollifier}, $\diver\psi_\varepsilon$ is
nonconstant for all sufficiently small $\varepsilon>0$. Moreover,
$\psi_\varepsilon\notin\Proj$ for small $\varepsilon$, since
$\psi_\varepsilon\to\psi$ locally uniformly and $\Proj$ is a
finite-dimensional space and hence closed under this convergence.
By Lemma~\ref{lem:closure}(\ref{item:closure-affine}), we have
$\pm\psi_\varepsilon\in\FlowApp(\Fass(\psi))$, so any flow we
can approximate using $\Fass(\psi_\varepsilon)$ can also be
approximated using $\Fass(\psi)$. We can now choose $Q_1$ and $Q_2$
from the quadratic Taylor terms in \eqref{eq:def_Qb}.

(1) To obtain $Q_1$ with nonzero divergence, we simply choose $b$
with $\nabla(\diver\psi)(b)\ne0$, which is possible since
$\diver\psi$ is nonconstant. By \eqref{eq:jet-div}, we can take
$Q_1=Q_b$.

(2) Since $\psi\notin\Proj$, the characterization of projective fields in
Claim~\ref{clm:all-radial} guarantees that $Q_c$ is nonradial at some point
$c$. Thus we can take $Q_2=Q_c$.
\begin{claim}{all-radial}
Let $d\ge2$, let $V\subset\R^d$ be a connected open set, and let $h\in C^3(V,\R^d)$.
Then $h$ is the restriction of a projective field to $V$ if and only if
the quadratic term $x\mapsto\tfrac12D^2h(b)(x,x)$ is radial for every
$b\in V$.
\end{claim}

Indeed, if each quadratic term is $(a(b)^\top x)x$, then
\eqref{eq:jet-div} gives $a=\nabla(\diver h)/(d+1)$. Symmetry of
third derivatives gives $\partial_i a_i=0$ and $2\partial_j a_i=\partial_i a_j$
for $i\ne j$. Since $a$ is a gradient, $Da=0$, so $a$ is constant
and $h(x)-(a^\top x)x$ is affine.

Applying Lemma~\ref{lem:jet} to $\psi$ and $-\psi$ now gives
$\pm Q_b,\pm Q_c\in\FlowApp(\Fass(\psi))$, as desired.
\end{proof}

\section{Image grids and convolutional controls}\label{sec:applications}
When the same field acts separately at two or more pixels, only the
divergence condition in Theorem~\ref{s:full-affine} is needed. We
show this first for full affine control and then for zero-padded convolutions.

\subsection{A shared nonlinearity at all pixels}\label{sec:data-channel}\label{sec:fixed-blocks}
We write an image or a feature map as
\begin{equation}\label{eq:data-channel-state}
 z=(z_1,\ldots,z_n),\qquad z_i\in\R^c,\qquad
 z\in(\R^c)^n\cong\R^D,\qquad D=nc\ge2.
\end{equation}
Here $z_i$ contains the $c$ channel values at pixel $i$, $n=HW$
for an $H\times W$ image, and $D$ is the dimension $d$ in
Theorem~\ref{s:full-affine}. Applying the same map
$\psi_0:\R^c\to\R^c$ at each pixel gives the field
\begin{equation}\label{eq:channel-field}
 \psi(z)=(\psi_0(z_1),\ldots,\psi_0(z_n)).
\end{equation}
With unrestricted affine controls, the corresponding flow is
\begin{equation}\label{eq:data-channel-ode}
 \dot z=A(t)z+b(t)+\alpha(t)\psi(z),\qquad z\in\R^D.
\end{equation}

\begin{corollary}[A shared pointwise nonlinearity]\label{cor:channelwise}\label{cor:data-channel}
Let $n\ge2$, $c\ge1$, and let $\psi_0:\R^c\to\R^c$ be locally Lipschitz.
For the field $\psi$ in \eqref{eq:channel-field}, either family
$\Fass(\psi)$ or $\Fsep(\psi)$ achieves the UAP if and only if
$\diver_w\psi_0$ is nonconstant.
For $c=1$, this is equivalent to $\psi_0$ being nonaffine.
\end{corollary}
\begin{proof}
Since the case $c=1$ reduces to the elementwise case in
Proposition~\ref{lem:known-coordinate-uap}, we only need to consider $c\ge2$.
Let us first show
that if $\psi$ is projective, it must be affine.
In fact,
if $\psi(z)=(\psi_0(z_1),\ldots,\psi_0(z_n))=Az +b + (a^\top z)z$ is projective
and we write $A=(A_{ij})$, $a=(a_1,\ldots,a_n)$ and $\psi=(\psi_1,\ldots,\psi_n)$
in pixel blocks, then the independence of the $i$th output block from $z_j$ ($i\ne j$) gives
\begin{equation}\label{eq:psii_zj}
 0 = \psi_i(z+h\delta_j) - \psi_i(z) =
 A_{ij}h+(a_j^\top h)z_i,
 \qquad \forall\, h,z_i\in\R^c.
\end{equation}
Here $z+h\delta_j$ denotes the vector obtained from $z$ by replacing $z_j$ with $z_j+h$.
Since we can vary $z_i$ freely in \eqref{eq:psii_zj}, we have
$a_j^\top h=0$ for every $h$. Since $n\ge2$, we can choose $i\ne j$ for each $j$,
so $a=0$ and $\psi$ is affine.
Therefore, the criterion in Theorem~\ref{s:full-affine} reduces to the condition
that $\diver_w\psi$ is nonconstant.
Denoting $\diver_w\psi_0$ by $q$, we can calculate
$\diver_w\psi$
as
$\diver_w\psi(z)=\sum_{i=1}^n q(z_i)$.
Since the $z_i$ vary independently, this sum is constant almost
everywhere if and only if $q$ is constant almost everywhere.
This completes the proof.
\end{proof}

Notice that in \eqref{eq:data-channel-ode} we use just one coefficient
$\alpha(t)$ for all pixels. If $n=1$ and $c\ge2$, the additional condition
$\psi_0\notin\Proj$ from Theorem~\ref{s:full-affine} is required unless
$\psi_0$ is globally Lipschitz.

In Section~\ref{sec:vnn-fields} we will apply Corollary~\ref{cor:channelwise}
with the roles of pixels and channels exchanged, since applying the same
spatial regularizer to each of $c\ge2$ channels gives $c$ blocks of
dimension $n$.

\subsection{Zero-padded convolutional controls}\label{sec:image-controls}
We now replace $A(t)$ in \eqref{eq:data-channel-ode} by a convolution
and use a single bias for all pixels and channels. Although the same
kernel acts at every pixel, we will see how zero padding allows us to
single out one pixel at a time. The role of padding in convolutional
networks was also studied in~\cite{he2022cnn,hwangkang}.
Let $\Lambda=\{1,\ldots,H\}\times\{1,\ldots,W\}$, put $N=HW\ge2$,
and take $n=N$ in \eqref{eq:data-channel-state}. With $c\ge1$ channels,
the total dimension is $D=Nc$.
Extend every tensor by zero outside $\Lambda$, denoting the extension by
$\widetilde z$. For odd $k\ge3$, offsets $|p|,|q|\le(k-1)/2$, and
$a,b\in\{1,\ldots,c\}$, define the elementary convolution kernel by
\begin{equation}\label{eq:elementary-convolution}
 \bigl(K_{(p,q,a,b)}z\bigr)_{h,w,r}
 =\delta_{ra}\,\widetilde z_{h+p,w+q,b},
 \qquad (h,w)\in\Lambda,\quad 1\le r\le c.
\end{equation}
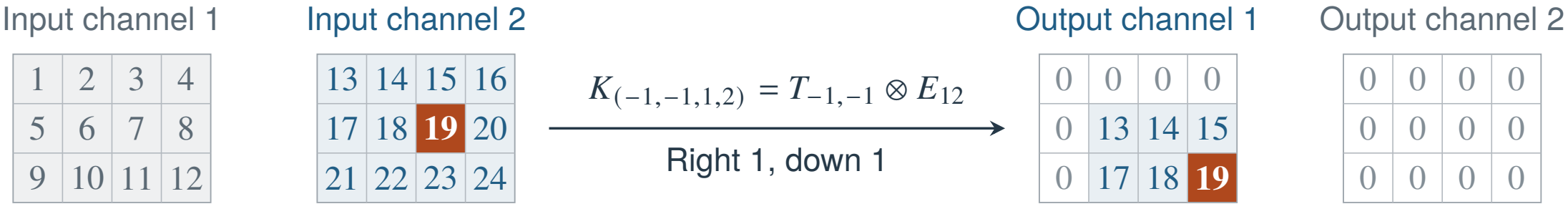
\begin{figure}[!htbp]
\centering
\definecolor{kernelblue}{HTML}{205D85}
\definecolor{kernelred}{HTML}{AF481D}
\definecolor{kernelink}{HTML}{253847}
\colorlet{kernelgray}{kernelink!75}
\begin{tikzpicture}[x=1pt,y=1pt,font=\footnotesize]
  \newcommand{\channelgrid}[4]{\begin{scope}[xshift=#1pt]
      \node[inner sep=0pt,font=\footnotesize\sffamily,text=#3] at (0,28) {#2};
      \foreach \val [count=\j from 0] in {#4} {
        \pgfmathsetmacro{\xx}{13*(mod(\j,4)-1.5)}
        \pgfmathsetmacro{\yy}{13*(1-floor(\j/4))}
        \begin{scope}[shift={(\xx,\yy)}]
          \ifnum\val=0
            \node[text=kernelink!57] at (0,0) {0};
          \else
            \ifnum\val=19
              \fill[kernelred] (-6.5,-6.5) rectangle (6.5,6.5);
              \node[white,font=\footnotesize\bfseries] at (0,0) {\val};
            \else
              \fill[#3!10] (-6.5,-6.5) rectangle (6.5,6.5);
              \node[text=#3] at (0,0) {\val};
            \fi
          \fi
        \end{scope}
      }
      \draw[kernelink!45,line width=.35pt] (-26,-19.5) rectangle (26,19.5);
      \foreach \u in {-13,0,13} \draw[kernelink!35,line width=.3pt] (\u,-19.5)--(\u,19.5);
      \foreach \v in {-6.5,6.5} \draw[kernelink!35,line width=.3pt] (-26,\v)--(26,\v);
    \end{scope}}
  \channelgrid{0}{Input channel 1}{kernelgray}{1,2,3,4, 5,6,7,8, 9,10,11,12}
  \channelgrid{80}{Input channel 2}{kernelblue}{13,14,15,16, 17,18,19,20, 21,22,23,24}
  \channelgrid{270}{Output channel 1}{kernelblue}{0,0,0,0, 0,13,14,15, 0,17,18,19}
  \channelgrid{350}{Output channel 2}{kernelgray}{0,0,0,0, 0,0,0,0, 0,0,0,0}
  \draw[-{Stealth[length=4pt,width=4pt]},kernelink,line width=.65pt]
    (115,0) -- node[above=1pt] {$K_{(-1,-1,1,2)}=T_{-1,-1}\otimes E_{12}$}
               node[below=1pt,font=\footnotesize\sffamily] {Right 1, down 1} (235,0);
\end{tikzpicture}
\caption{A zero-padded convolution from channel $2$ to channel $1$.}
\label{fig:kernel-action}
\end{figure}
Let $z^{(b)}\in\R^N$ be the image in channel $b$. Ordering the entries
by pixel and then by channel gives $z=\sum_{b=1}^c z^{(b)}\otimes e_b$,
where $\otimes$ denotes the Kronecker product.
By \eqref{eq:elementary-convolution}, $K_{(p,q,a,b)}$ shifts the image
in channel $b$ and puts the result in channel $a$, setting all other
output channels to zero (see Figure~\ref{fig:kernel-action}). In other words,
\begin{equation}\label{eq:kernel-tensor-product}
 K_{(p,q,a,b)}=T_{p,q}\otimes E_{ab},\qquad
 K_{(p,q,a,b)}z=(T_{p,q}z^{(b)})\otimes e_a,
\end{equation}
where $(T_{p,q}u)_{h,w}=\widetilde u_{h+p,w+q}$ and $E_{ab}=e_ae_b^\top$.

We number the $s=k^2c^2$ kernels as $K_1,\ldots,K_s$ and choose their
coefficients independently, even if the matrices are linearly dependent
on a small grid.
Using these kernels and the shared field in \eqref{eq:channel-field}
with $n=N$, we obtain the flow
\begin{equation}\label{eq:conv-flow}
 \dot z=\sum_{\nu=1}^s\gamma_\nu(t)K_\nu z
       +\beta(t)\mathbf1_D+\alpha(t)\psi(z),
 \qquad z\in\R^{N\times c}.
\end{equation}
Here $\gamma_\nu(t),\beta(t),\alpha(t)\in\R$ are independent
piecewise constant controls of unrestricted sign and amplitude.
The same bias $\beta(t)$ is used at every pixel and in every channel. Setting $\alpha=0$
gives the family of affine fields $\F_{\rm conv}$.

\begin{theorem}[The UAP criterion for zero-padded convolutional flows]\label{thm:conv-flow}
Let $H,W,c\ge1$, $HW\ge2$, and let $k\ge3$ be odd.
For every locally Lipschitz map $\psi_0:\R^c\to\R^c$, the flow
\eqref{eq:conv-flow} achieves the UAP if and only if
$\diver_w\psi_0$ is nonconstant.
For $c=1$, this is equivalent to $\psi_0$ being nonaffine.
\end{theorem}
\begin{proof}
Since the control family $\F$ in \eqref{eq:conv-flow} satisfies
$\F\subseteq\Fsep(\psi)$, necessity follows from Corollary~\ref{cor:channelwise}.
To prove sufficiency, suppose that $\diver_w\psi_0$ is nonconstant,
so that the same corollary gives the UAP for
$\Fass(\psi)=\F_0\cup\{\pm\psi\}$.
We already have $\pm\psi,\pm\mathbf1_D\in\F$, and once we have
all linear fields, we can obtain any constant field by choosing
$A$ in $[Az,\mathbf1_D]=-A\mathbf1_D$. Thus, by Lemma~\ref{lem:closure},
we only need to show that every linear field belongs to $\FlowApp(\F)$.

We will again use Lie brackets and consider the cases $c\ge2$ and $c=1$ separately.

(1) The case of $c\ge2$. To generate all linear fields, it suffices to generate all
the matrix units. With zero padding, it is easy to obtain any spatial
matrix unit as a product of the shifts $T_{p,q}$ in \eqref{eq:kernel-tensor-product}.
It remains to obtain such products by taking Lie brackets. Since
$[Az,Bz]=(BA-AB)z$, we would like one of the two products to vanish.
We can do this by choosing two distinct channels $a\ne b$, since
$E_{ab}E_{bb}=E_{ab}$ and $E_{bb}E_{ab}=0$. Thus, for any
$B\in\R^{N\times N}$, we have
\begin{equation}\label{eq:channel-shift-product}
 [(T_{p,q}\otimes E_{bb})z,(B\otimes E_{ab})z]
  =(BT_{p,q}\otimes E_{ab}E_{bb})z - (T_{p,q} B \otimes E_{bb}E_{ab})z
 =(BT_{p,q}\otimes E_{ab})z.
\end{equation}
Starting with $K_{(0,0,a,b)}=I_N\otimes E_{ab}$, we can thus multiply
by one shift at a time to obtain all matrix units between distinct
channels. To connect two pixels in the same channel, we first go to
another channel and then come back, which gives us the remaining
off-diagonal units.
Taking the bracket of each such unit with its transpose gives the
differences of diagonal units. Since the central kernels also give the
identity, we obtain the following claim. As we saw at the start of
the proof, this gives
$\F_0\subseteq\FlowApp(\F_{\rm conv})\subseteq\FlowApp(\F)$.
\begin{claim}{multichannel-linear}
If $c\ge2$, the fields $z\mapsto K_\nu z$ generate every linear field
on $\R^D$ by real linear combinations and Lie brackets.
\end{claim}

(2) The case of $c=1$. Although we can no longer choose $a\ne b$
in \eqref{eq:channel-shift-product}, we can still apply the shifts
in (1) to $\mathbf1_N$. Indeed, since $[Az,b]=-Ab$ for a constant
field $b$, we can obtain each $e_i$ by taking successive Lie brackets.
To single out the value at pixel $i$, we can use the quadratic field
$Q(z)=(z_1^2,\ldots,z_N^2)$, since $[e_i,Q](z)=2z_i e_i$.
Moreover, if $T_{p,q}$ shifts pixel $j$ to a neighboring pixel $i$,
then $[z_i e_i,[T_{p,q}z,z_j e_j]]=z_j e_i$. Since any two pixels
can be connected by a path of neighboring pixels, we obtain the
following claim.
\begin{claim}{single-channel-affine}
If $c=1$, the fields in $\F_{\rm conv}$ together with $Q$ generate
every affine field on $\R^N$ by real linear combinations and Lie brackets.
\end{claim}
By Claim~\ref{clm:single-channel-affine}, it remains to show that
$\pm Q\in\FlowApp(\F)$. For this purpose, we use finite differences as in
Lemma~\ref{lem:jet}, but here it suffices to use the same translation
and scaling at every pixel. Indeed, the central kernel and the broadcast
bias give
$T(z)=t\mathbf1_N+rz$ and $T^{-1}$ in $\HH(\F_{\rm conv})$ for
$t\in\R$ and $r>0$. Thus by \eqref{eq:affine-flow-conjugation},
$\pm r^{-1}\psi\circ T$ and hence $\pm\psi\circ T$ belong to $\FlowApp(\F)$.

Since $\psi_0$ need not be twice differentiable, we first replace
it by its mollification $g=\rho_\delta*\psi_0$, which is nonaffine
for all sufficiently small $\delta>0$ by Lemma~\ref{lem:mollifier}.
Let $G(z)=(g(z_i))_{i=1}^N$.
Here we only need translations by the same amount at every pixel, since
\begin{equation}\label{eq:single-channel-smoothing}
 G(t\mathbf1_N+rz)=\int_{\R}\rho_\delta(s)\psi((t-s)\mathbf1_N+rz)\,\mathrm ds.
\end{equation}
Approximating this integral by finite sums as in the proof of
Lemma~\ref{lem:closure}(\ref{item:closure-affine}), we obtain $\pm G\circ T\in\FlowApp(\F)$.
Since $g$ is nonaffine, we can choose $t_0$ with $g''(t_0)\ne0$
and expand $g$ at $t_0$ to obtain, locally uniformly as $\lambda\to 0^+$,
\begin{equation}\label{eq:single-channel-difference}
 \frac{G(t_0\mathbf1_N+2\lambda z)-2G(t_0\mathbf1_N+\lambda z)
             +g(t_0)\mathbf1_N}{\lambda^2g''(t_0)}
 \longrightarrow Q(z).
\end{equation}
Taking $t=t_0$ and $r=2\lambda$ or $\lambda$ in $T$, we see that
both signs of the field on the left belong to $\FlowApp(\F)$. Thus
Lemma~\ref{lem:closure}(\ref{item:closure-limit}) gives $\pm Q\in\FlowApp(\F)$, which completes
the proof.
\end{proof}

Notice that in both cases we used only $\F_{\rm conv}\cup\{\pm\psi\}$,
so the same criterion holds if we apply the affine and nonlinear
terms in separate steps.

\begin{remark}\label{rem:padding}
To see why we use zero padding in Theorem~\ref{thm:conv-flow}, let us
set all the input entries in Figure~\ref{fig:kernel-action} to $1$.
In output channel~$1$, we then get zeros in the first row and column
and ones elsewhere, whereas with periodic, replicated, or reflection
padding we get ones everywhere.
In fact, with any of these three padding rules, a spatially
constant image remains so throughout the flow \eqref{eq:conv-flow},
since we also use the same bias and the same $\psi_0$ at every pixel.
This already rules out the UAP.
\end{remark}

\section{Applications to nonlinear modules in neural networks}\label{sec:modules}\label{sec:activations}
To apply our results to a given activation, we first need to relate
it to the field $\psi$ in \eqref{eq:control-affine-model}.

\subsection{From neural flows to activation functions}\label{sec:discretization}
For this purpose, let us apply forward--backward splitting to
\eqref{eq:control-affine-model}~\cite[Section~2.2]{chen2026neuralflow}.
Over a time interval of length $\Delta t$ with constant controls,
we take an explicit affine step and an implicit nonlinear step,
\begin{equation}\label{eq:flow-splitting}
 y^\ell=z^{\ell-1}+\Delta t\,(A^\ell z^{\ell-1}+b^\ell),\qquad
 z^\ell=y^\ell+\tau_\ell\psi(z^\ell),\qquad \tau_\ell=\Delta t\,\alpha^\ell.
\end{equation}
If the second equation has a unique solution for each $y^\ell$, we
can combine the two steps into one network layer
\begin{equation}\label{eq:splitting-network}
 z^\ell=\sigma^\ell(M_\ell z^{\ell-1}+\Delta t\,b^\ell),\qquad
 \sigma^\ell=(\mathrm{id}-\tau_\ell\psi)^{-1},
\end{equation}
where $M_\ell=I+\Delta t\,A^\ell$.
Thus the activation is the implicit step for $\psi$.
Examples of splitting schemes arise in PottsMGNet and the
analysis of transformers~\cite{tai2024potts,tai2026transformers}.
For comparison, a residual layer $x+hW\sigma(Ax+b)$ is an explicit
Euler step for $\dot x=W(t)\sigma(A(t)x+b(t))$~\cite{ruiz2023},
where $\sigma$ enters the field itself.
Applying the same splitting to \eqref{eq:conv-flow} gives a layer
with a shared bias and a common activation at all pixels. Here
$M_\ell$ is still a zero-padded convolution, since the central kernel
can represent the identity.

For a single-valued field $\psi$, the activation in
\eqref{eq:splitting-network} is one-to-one, since $z^\ell$ determines
$y^\ell=z^\ell-\tau_\ell\psi(z^\ell)$. To allow for activations such as
ReLU that are not one-to-one, we can take $\tau_\ell>0$ and replace
$\psi$ by the negative subdifferential
of a proper, lower semicontinuous convex function $R$.
The second equation in \eqref{eq:flow-splitting}
then becomes $y^\ell-z^\ell\in\tau_\ell\partial R(z^\ell)$, giving
a layer with proximal activation $\sigma^\ell=\prox_{\tau_\ell R}$
as in~\cite[Model~1.1]{combettes2020vi} (see Section~\ref{sec:vnn-fields}).

Conversely, given an activation $\sigma_0$, we would like to
find a field $\psi$ whose implicit step is $\sigma_0$. To this end,
fix $\tau>0$ and suppose $\sigma_0$ maps $\R^d$ bijectively onto an open
set $U$ and has a locally Lipschitz inverse.
Substituting $y=\sigma_0^{-1}(u)$ into $u=y+\tau\psi(u)$ gives
\begin{equation}\label{eq:field-from-activation}
 \psi(u)=\frac{u-\sigma_0^{-1}(u)}{\tau},\qquad u\in U.
\end{equation}
For example, the sigmoid $\sigma_0(s)=(1+e^{-s})^{-1}$ has inverse
$\log(u/(1-u))$, so at $\tau=1$ the field
$\psi(u)=u-\log(u/(1-u))$ on $(0,1)$ gives the sigmoid exactly.
The choice of $\tau$ matters, since by \eqref{eq:field-from-activation}
two distinct step sizes can give the same $\sigma_0$ for a fixed
$\psi$ only if $\psi=0$ and $\sigma_0=\mathrm{id}$.

For an invertible scalar activation, we can do this calculation one
coordinate at a time. We next consider activations that mix channels
at a pixel or couple different pixels.

\subsection{Normalization layers}\label{sec:normalization-activation}
For layer normalization we cannot use \eqref{eq:field-from-activation}
directly, since adding the same number to all channels leaves the
output unchanged. To remove this ambiguity, we subtract the mean and work in the
subspace of vectors with mean zero. As in~\cite{tai2026transformers,xu2019layer},
we consider layer normalization before the learned scaling and bias.
For $x\in\R^p$, $p\ge2$,
let $\bar x=p^{-1}\sum_{i=1}^p x_i$ and fix $\eps>0$. We use an
orthonormal basis of $\mathbf1_p^\perp$ and write its vectors as the
columns of $Q\in\R^{p\times m}$, where $m=p-1$.
Since $QQ^\top x=x-\bar x\mathbf1_p$, we have
\begin{equation}\label{eq:layer-normalization}
 \frac{x-\bar x\mathbf1_p}{\sqrt{\eps+p^{-1}\|x-\bar x\mathbf1_p\|^2}}
 =\sqrt p\,Q\,\sigma_{\rm norm}(Q^\top x),\qquad
 \sigma_{\rm norm}(v)=\frac{v}{\sqrt{p\eps+\|v\|^2}}.
\end{equation}
We can now use \eqref{eq:field-from-activation} in the zero-mean
subspace, since $\sigma_{\rm norm}$ maps $\R^m$ bijectively onto
the open unit ball $B$ with inverse $u\mapsto\sqrt{p\eps}\,u/\sqrt{1-\|u\|^2}$. Taking
$\sigma_0=\sigma_{\rm norm}$ and $\tau=1$ gives
\begin{equation}\label{eq:norm-field}
 \psi_{\rm norm}(u)=g(\|u\|^2)u,\qquad
 g(s)=1-\sqrt{\frac{p\eps}{1-s}},\qquad u\in B.
\end{equation}

To check both conditions of Theorem~\ref{s:full-affine}, we only
need to compute the divergence, since the divergence of a projective
field $Au+b+(a^\top u)u$ is the affine function $\tr A+(m+1)a^\top u$.
On the other hand, writing $s=\|u\|^2$ in \eqref{eq:norm-field}, we obtain
\begin{equation}\label{eq:norm-divergence}
 \diver\psi_{\rm norm}(u)
 =\sum_{i=1}^m\bigl(g(s)+2u_i^2g'(s)\bigr)
 =m\,g(s)-\frac{\sqrt{p\eps}\,s}{(1-s)^{3/2}}.
\end{equation}
Since the divergence tends to $-\infty$ as $\|u\|\to1$ and every
affine function is bounded on $B$, the divergence is nonconstant
and $\psi_{\rm norm}$ cannot be projective.

Although $\psi_{\rm norm}$ is defined only on $B$, the proof of
Theorem~\ref{s:full-affine} still works on $\R^m$ for $m\ge2$.
Indeed, by \eqref{eq:jet-div} and Claim~\ref{clm:all-radial}, both
Taylor terms can be chosen at points of $B$. For any such point
$b$ and any compact set $K\subset\R^m$, the affine map
$T_\lambda(x)=b+\lambda x$ in the proof of Lemma~\ref{lem:jet}
sends $K$ into $B$ for sufficiently small $\lambda>0$. Only the
short nonlinear step between $T_\lambda$ and $T_\lambda^{-1}$
has to stay in $B$. Thus $\Fass(\psi_{\rm norm})$ achieves the UAP
on $\R^m$ even when the initial states lie outside $B$.

With the same normalization at $N\ge2$ pixels, convolutional
controls suffice even for $m=1$. Take $\F$ in \eqref{eq:conv-flow}
with $c=m$ and $\psi_0=\psi_{\rm norm}$.
Since $Q^\top\mathbf1_p=0$, the shared bias is added to the
$m$ reduced coordinates at each pixel, as centering would cancel
a common bias on the original $p$ channels.
Choose $u_0\in B$ with
$\nabla(\diver\psi_0)(u_0)\ne0$ and put $b=(u_0,\ldots,u_0)$.
By \eqref{eq:jet-div}, the quadratic term $Q_b$ of the shared field
has nonzero divergence. As it acts separately at each pixel,
it is nonradial by the argument in Corollary~\ref{cor:channelwise}.
Thus $Q_b$ serves as both $Q_1$ and $Q_2$ in Lemma~\ref{lem:quadratic}.

For $m\ge2$, Claim~\ref{clm:multichannel-linear} and the shared bias
give all affine fields in $\FlowApp(\F)$, so Lemma~\ref{lem:jet}
gives $\pm Q_b$ as above. Since the transformed compact set lies
strictly inside $B^N$, small errors in the affine steps still allow
the short nonlinear steps to stay in $B^N$.

For $m=1$, we reverse the order. Here
$Q_b(z)=\tfrac12\psi_0''(u_0)(z_1^2,\ldots,z_N^2)$ with
$\psi_0''(u_0)\ne0$. The central kernel and shared bias already give
the uniform scalings and translations along $\mathbf1_N$ needed in
Lemma~\ref{lem:jet}. Thus we obtain $\pm Q_b$ first and then all affine
fields by Claim~\ref{clm:single-channel-affine}. In both cases,
Lemma~\ref{lem:quadratic} gives all polynomial fields in
$\FlowApp(\FlowApp(\F))=\FlowApp(\F)$, so the UAP follows as in the
proof of Theorem~\ref{s:full-affine}.

\subsection{Variational neural networks}\label{sec:vnn-fields}
Combettes and Pesquet~\cite{combettes2020vi,combettes2020}
studied the stability and fixed points of discrete networks with
proximal or averaged activations. Here we study the UAP of the
corresponding continuous-time flows. In addition to recovering familiar
layers~\cite{tai2024potts,tai2026transformers}, splitting can give
new ones~\cite{tvmg2026}. In particular, the activation can be the
proximal map of a proper, lower semicontinuous convex function
$R:\R^d\to(-\infty,+\infty]$, given for $\tau>0$ by
\begin{equation}\label{eq:proximal-activation}
 \prox_{\tau R}(y)=\underset{u\in\R^d}{\arg\min}
 \left\{R(u)+\frac{\|u-y\|^2}{2\tau}\right\}.
\end{equation}
For example, if $R$ is zero on the nonnegative orthant and $+\infty$
elsewhere, we obtain ReLU, which is not invertible. As in Section~\ref{sec:discretization},
$y-u\in\tau\partial R(u)$ gives the implicit step even when
$\partial R(u)$ contains several values.

To obtain a single-valued field, we use the Moreau envelope
$e_\mu R$, the minimum value in \eqref{eq:proximal-activation} with
$\tau=\mu>0$. Its negative gradient is globally $\mu^{-1}$-Lipschitz
and satisfies~\cite{bauschke2017convex,moreau1965}
\begin{equation}\label{eq:moreau-field}
 \psi_\mu=-\nabla e_\mu R=\frac{\prox_{\mu R}-\mathrm{id}}{\mu}.
\end{equation}
Thus we can test the flow criterion directly on the proximal map.

\begin{proposition}[A criterion for Moreau gradient fields]\label{prop:moreau-uap}
Let $d\ge2$ and let $R:\R^d\to(-\infty,+\infty]$ be proper, lower
semicontinuous, and convex. For each $\mu>0$, $\Fass(\psi_\mu)$
achieves the UAP if and only if $\prox_{\mu R}$ is nonaffine.
\end{proposition}
\begin{proof}
Since $\psi_\mu$ is globally Lipschitz, by Theorem~\ref{s:full-affine}(\ref{item:full-affine-global})
we only need to check whether $\diver_w\psi_\mu$ is constant.
The following claim allows us to do this without differentiating $\prox_{\mu R}$.
\begin{claim}{gradient-affine}
Let $\psi=\nabla F$ be globally Lipschitz on $\R^d$. Then
$\diver_w\psi$ is constant if and only if $\psi$ is affine.
\end{claim}
Indeed, for a gradient field with constant weak divergence,
$\Delta\psi=\nabla(\diver_w\psi)=0$ in the sense of distributions.
Thus $\psi$ is harmonic by Weyl's lemma~\cite[Lecture~4, p.~33]{simon},
and its first derivatives are bounded and harmonic, hence constant
by Liouville's theorem~\cite[Section~2.2]{evans2010pde}.
Since \eqref{eq:moreau-field} shows that $\psi_\mu$ is affine
exactly when $\prox_{\mu R}$ is affine, Claim~\ref{clm:gradient-affine}
gives the desired equivalence.
\end{proof}

To see how the implicit step for the smoothed field $\psi_\mu$
is related to the original activation $\prox_{\tau R}$, let
$x=y+\tau\psi_\mu(x)$ and $p=\prox_{\mu R}(x)$.
By \eqref{eq:moreau-field},
$(y-x)/\tau=(x-p)/\mu\in\partial R(p)$. Adding $y-x$ and $x-p$,
we see that $(y-p)/(\mu+\tau)\in\partial R(p)$, that is,
$p=\prox_{(\mu+\tau)R}(y)$. Solving for $x$ gives the formula below.
For the convergence, let $q=\prox_{\tau R}(y)$. Since $(y-q)/\tau\in\partial R(q)$,
monotonicity of $\partial R$ gives $\langle x-q,p-q\rangle\le0$, hence
$\|x-q\|\le\mu\|y-q\|/(\mu+\tau)$, which tends to zero uniformly
on compact sets.
\begin{claim}{moreau-resolvent}
For $R$ as in Proposition~\ref{prop:moreau-uap} and any $\mu,\tau>0$,
\begin{equation}\label{eq:moreau-resolvent}
 (\mathrm{id}-\tau\psi_\mu)^{-1}
 =\frac{\mu}{\mu+\tau}\,\mathrm{id}
  +\frac{\tau}{\mu+\tau}\,\prox_{(\mu+\tau)R}.
\end{equation}
For each fixed $\tau>0$, these maps converge to $\prox_{\tau R}$
uniformly on compact sets as $\mu\to 0^+$.
\end{claim}
Since $\psi_\mu=-\nabla e_\mu R$, the implicit step in
\eqref{eq:moreau-resolvent} is itself a proximal map, namely
$\prox_{\tau e_\mu R}$. If $R$ attains its minimum at zero, so does
$e_\mu R$, and hence this activation fixes zero as in~\cite{combettes2020vi}.

We now apply Proposition~\ref{prop:moreau-uap} to scalar
activations, softmax, and image regularizers. In all three cases,
it suffices to check whether $\prox_R$ is nonaffine. Indeed, for
any $\mu>0$, the graph of $\prox_{\mu R}$ is the image of the graph
of $\partial R$ under the invertible linear map
$(u,v)\mapsto(u+\mu v,u)$. Thus whether $\prox_{\mu R}$ is affine
does not depend on $\mu$.

\paragraph{Scalar proximal activations.}
Combettes and Pesquet~\cite[Proposition~2.3]{combettes2020vi} showed
that a scalar activation $\sigma$ is the proximal map of a proper,
lower semicontinuous convex function $r$ with a minimum at zero if
and only if $\sigma$ is nondecreasing, nonexpansive, and vanishes at zero.
For $R(x)=\sum_{i=1}^d r(x_i)$, $\prox_R$ applies $\sigma$
coordinatewise, as for ReLU or tanh. Thus for $d\ge2$,
$\Fass(\psi_\mu)$ achieves the UAP for every $\mu>0$ exactly
when $\sigma$ is nonaffine, by Proposition~\ref{prop:moreau-uap}
or, in this case, Proposition~\ref{lem:known-coordinate-uap}. By
Claim~\ref{clm:moreau-resolvent}, the implicit steps for these fields at
$\tau=1$ converge to $\sigma$ applied coordinatewise as $\mu\to 0^+$.

\paragraph{Softmax.}
The same criterion applies to softmax, which mixes
coordinates and, for $d\ge2$, maps $\R^d$ into the simplex
$\Delta^d=\{u\in\R^d:u_i\ge0,\ \sum_i u_i=1\}$. Adding a common
constant to all input coordinates leaves the output unchanged, so
again \eqref{eq:field-from-activation} cannot be used directly.
To obtain the usual softmax from the proximal representation of
centered softmax given by Combettes and Pesquet~\cite[Example~2.23]{combettes2020vi},
we use the regularizer on the simplex without translating its argument,
\begin{equation}\label{eq:softmax-regularizer}
 R(u)=\sum_{i=1}^d u_i\log u_i-\tfrac12\|u\|^2
 \quad(u\in\Delta^d),\qquad R(u)=+\infty\quad(u\notin\Delta^d),
\end{equation}
with $0\log0=0$. This function is convex because
$(t\log t-t^2/2)''=1/t-1\ge0$ on $(0,1]$ and the summand is continuous
at zero. At $\tau=1$, the two quadratic terms in $u$ cancel in
\eqref{eq:proximal-activation}, so we are left with minimizing
$\sum_i u_i\log u_i-y^\top u$ on $\Delta^d$. At the softmax vector $S(y)$, we have
$\log S_i(y)+1-y_i=1-\log\sum_j e^{y_j}$ for every $i$, so the
derivative vanishes in every direction of zero sum. By strict
convexity, $S(y)$ is therefore the unique minimizer.
Consequently,
\begin{equation}\label{eq:softmax-prox}
 \prox_R(y)_i=S_i(y)=\frac{e^{y_i}}{\sum_{j=1}^d e^{y_j}},\qquad
 \psi_1(y)=S(y)-y.
\end{equation}
Since $S$ is bounded and nonconstant, it cannot be affine, so
$\prox_{\mu R}$ is nonaffine for every $\mu>0$.
Thus $\Fass(\psi_\mu)$ achieves the UAP by Proposition~\ref{prop:moreau-uap},
and the implicit steps at $\tau=1$ converge to $S$ as $\mu\to 0^+$
by Claim~\ref{clm:moreau-resolvent}.

\paragraph{Regularizers that couple pixels.}
For a single-channel image with $d=HW\ge2$ pixels, let us consider
three regularizers from~\cite{tvmg2026}, namely discrete total
variation (TV), nonlocal TV, and weighted sums of absolute discrete
cosine transform (DCT) coefficients. With fixed weights, we can write
all three in the form
\begin{equation}\label{eq:seminorm-regularizer}
 R(x)=\sum_{\ell=1}^r w_\ell\|B_\ell x\|,\qquad
 w_\ell\ge0,\qquad L_R=\sum_{\ell=1}^r w_\ell\|B_\ell\|.
\end{equation}
Here the linear maps $B_\ell$ compute local differences, weighted
differences between selected pixels, or individual transform
coefficients of image patches, respectively.
We assume that $R$ is nonzero and that both $w_\ell$ and
$B_\ell$ are independent of the input image. In particular, for
nonlocal TV we fix the weights instead of computing them from each
input image as in~\cite{tvmg2026}.

By Proposition~\ref{prop:moreau-uap}, we need only show that
$\prox_{\mu R}$ is nonaffine. Since $R$ is a seminorm with Lipschitz constant $L_R$, every
subgradient has norm at most $L_R$, and this bound applies in
particular to
$(x-\prox_{\mu R}(x))/\mu\in\partial R(\prox_{\mu R}(x))$.
Since $R$ also attains its minimum at zero, we obtain
\begin{equation}\label{eq:seminorm-displacement}
 \|\prox_{\mu R}(x)-x\|\le\mu L_R,\qquad \prox_{\mu R}(0)=0.
\end{equation}
If $\prox_{\mu R}$ were affine, it would be linear since it fixes zero.
Its difference from the identity would then be linear and uniformly
bounded on $\R^d$, hence zero. But then $0\in\partial R(x)$ for every $x$, so every point would
minimize $R$, contradicting our assumption that $R$ is nonzero.
Thus $\Fass(\psi_\mu)$ achieves the UAP.

Since the Moreau field may couple different pixels, we cannot
apply Theorem~\ref{thm:conv-flow} directly to convolutional controls.
For $c\ge2$, however, we can exchange the roles of pixels
and channels in Corollary~\ref{cor:channelwise}. Indeed, if we apply
the same Moreau field to each channel, then in the notation of
Section~\ref{sec:image-controls} we replace $\psi$ in \eqref{eq:conv-flow}
by $\Psi(z)=\sum_{b=1}^c\psi_\mu(z^{(b)})\otimes e_b$.
Since $\psi_\mu$ has nonconstant weak divergence by
Claim~\ref{clm:gradient-affine}, Corollary~\ref{cor:channelwise}
gives the UAP under full affine control. Moreover, as shown in the
proof of Theorem~\ref{thm:conv-flow}, for $c\ge2$ we can approximate
each affine flow using only zero-padded
convolutions and a scalar broadcast bias.
Thus Lemma~\ref{lem:closure}(\ref{item:closure-transfer}) gives the UAP with the convolutional
controls of Section~\ref{sec:image-controls}.
For $c=1$, this argument no longer applies, since in that
case we used a nonlinearity acting on each pixel separately to
obtain all affine fields.

To see why zero padding matters here, let us consider TV
and nonlocal TV. Since a constant image minimizes either penalty,
the proximal map fixes it and hence $\psi_\mu$ vanishes there by
\eqref{eq:moreau-field}. Thus, if we use replicated padding in the
convolutional controls, spatially constant images remain spatially
constant, which rules out the UAP as in the remark after
Theorem~\ref{thm:conv-flow}.

\section{Conclusions}\label{sec:conclusion}
For $d\ge2$, a fixed locally Lipschitz field gives the UAP under
full affine control exactly when it is nonprojective and has
nonconstant weak divergence. For the same field acting separately
at two or more pixels, only the divergence condition is needed,
even with one channel, zero-padded convolutions of odd kernel size
$k\ge3$, and a single shared bias.
Viewing a layer as a splitting step~\cite{tai2024potts,tai2026transformers}
relates the activation to simultaneous control, as in the study of
residual networks~\cite{ruiz2023}.
For layer normalization, the two conditions can be checked after
removing the mean. For Moreau gradient fields under full affine
control, the UAP is equivalent to nonaffinity of the proximal map.
This criterion covers ReLU and tanh~\cite{combettes2020vi},
softmax, and the proximal maps of TV, nonlocal TV, and DCT penalties
with fixed weights.

Our proofs leave open how large the controls must be and how many
switches we need for a given accuracy. To estimate these quantities,
we may be able to use results on neural ODEs and ensemble
control~\cite{ruiz2023,scagliotti2025} and on approximation
rates for semiautonomous neural ODEs~\cite{li2026universal}.
For applications to networks, we would
also like to determine when a discretization retains the UAP.
For optimal controls, it remains to be seen whether the
turnpike property studied for residual networks~\cite{geshkovski2022turnpike}
also holds for \eqref{eq:control-affine-model}.

\section*{Disclosure on AI Use}
\addcontentsline{toc}{section}{Disclosure on AI Use}
The authors used OpenAI Codex to help search the literature, check
references, work through mathematical derivations, draft and edit the
main text and appendix, and prepare the figures in both.
The authors assume responsibility for all content.

\begin{appendices}
\counterwithin{figure}{section}
\section{Proofs of the claims}\label{app:proofs}

\Needspace{10\baselineskip}
\subsection{Proof of Claim~\ref{clm:volume} (volume scaling)}\label{sec:volume}

\begin{restatement}
Let $\psi:U\to\R^d$ be locally Lipschitz on an open set $U\subseteq\R^d$
with constant weak divergence $\theta$. For $t\ge0$, if $\Omega_t$ denotes
the domain of the flow map $\phi_\psi^t$, then
$|\phi_\psi^t(D)|=e^{\theta t}|D|$ for every bounded Borel set $D$
with $\overline D\subset\Omega_t$, where $|D|$ denotes Lebesgue measure.

We also have the following continuity property for an open ball $D$
and homeomorphisms $G_n$ and $G$ from neighborhoods of $\overline D$
onto open subsets of $\R^d$. If $G_n\to G$ uniformly
on $\overline D$ and $G$ is locally Lipschitz, then
$|G_n(D)|\to|G(D)|$.
\end{restatement}

\begin{proof}
We first prove the second assertion, which we will use to pass from
smooth fields to locally Lipschitz fields.
To compare $G_n(D)$ with $G(D)$ for $D=B_r(c)$, let us apply
$G^{-1}$ to both sets as in Figure~\ref{fig:volume-limit}, so that
we only need to compare $H_n(D)$ with $D$, where $H_n=G^{-1}\circ G_n$.
Since $G(\overline D)$
is a compact subset of the open range of $G$, $H_n$ is well defined
on $\overline D$ for large $n$ and converges uniformly to the identity.

Choose $\delta\in(0,r/2)$ so small that $\overline{B_{r+\delta}(c)}$
lies in the domain of $G$. For large $n$, $H_n$ moves each point
of $\overline D$ by less than $\delta$. Hence
\begin{equation}\label{eq:app-ball-inclusions}
 D^-_\delta\subset H_n(D)\subset D^+_\delta,\qquad
 D^\pm_\delta=B_{r\pm\delta}(c).
\end{equation}
The second inclusion is immediate. For the first, note that
$H_n(c)$ lies in $D^-_\delta$, while the boundary
$\partial H_n(D)=H_n(\partial D)$ lies outside $D^-_\delta$.
The line segment joining $H_n(c)$ to any point of $D^-_\delta$
therefore starts in $H_n(D)$ and never meets its boundary, so the
whole segment lies in $H_n(D)$.

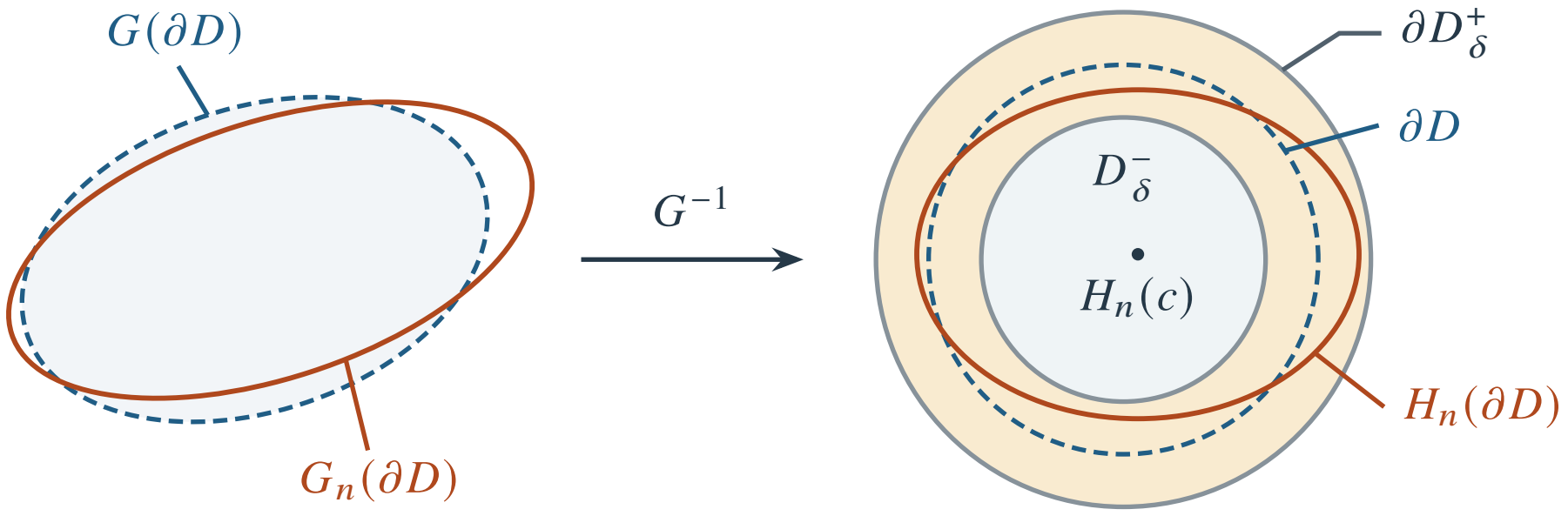
\begin{figure}[!htb]
\centering
\begin{tikzpicture}[
    x=1cm,y=1cm,font=\small,
    refcurve/.style={draw=volblue,line width=1pt,dash pattern=on 3.1pt off 1.7pt},
    newcurve/.style={draw=volred,line width=1.1pt},
    guide/.style={draw=volink!80,line width=1pt},
    border/.style={draw=volink!55,line width=1pt}]
  \begin{scope}[rotate=18,xscale=1.23,yscale=.78]
    \fill[volblue!6] (0,0) circle[radius=1.48];
    \draw[refcurve] (0,0) circle[radius=1.48];
    \draw[newcurve] (.11,.04) ellipse[x radius=1.68,y radius=1.25];
    \coordinate (Gedge) at (0,1.48);
    \coordinate (Gnedge) at ({.11+1.68*cos(-82)},{.04+1.25*sin(-82)});
  \end{scope}
  \node[volblue] at (-.6,1.72) {$G(\partial D)$};
  \draw[volblue,line width=1pt] (-.58,1.47) -- (Gedge);
  \node[volred] at (.95,-1.68) {$G_n(\partial D)$};
  \draw[volred,line width=1pt] (.86,-1.45) -- (Gnedge);
  \draw[-{Stealth[length=2.4mm]},volink,line width=1pt]
    (2.48,0) -- node[above=3pt] {$G^{-1}$} (4.17,0);
  \begin{scope}[shift={(6.6,0)}]
    \filldraw[fill=volsand,border] (0,0) circle[radius=1.88];
    \filldraw[fill=volblue!7,border] (0,0) circle[radius=1.08];
    \draw[refcurve] (0,0) circle[radius=1.48];
    \draw[newcurve] (.11,.04) ellipse[x radius=1.68,y radius=1.25];
    \fill[volink] (.11,.04) circle[radius=1.35pt];
    \node[volink,anchor=north] at (.11,.00) {$H_n(c)$};
    \node[volink] at (0,.62) {$D^-_\delta$};
    \draw[guide] (50:1.88) -- (1.64,1.72) -- (1.96,1.72)
       node[right,volink] {$\partial D^+_\delta$};
    \draw[volblue,line width=1pt] (34:1.48) -- (1.94,1.02)
       node[right,volblue] {$\partial D$};
    \draw[volred,line width=1pt] (1.454,-.71) -- (1.98,-1.12)
       node[right,volred] {$H_n(\partial D)$};
  \end{scope}
\end{tikzpicture}
\caption{The boundary of $H_n(D)$ stays in the shaded band, while
$H_n(c)$ lies in the inner ball.}
\label{fig:volume-limit}
\end{figure}

Applying $G$ to the inclusions gives
\begin{equation}\label{eq:app-volume-bounds}
 |G(D^-_\delta)|\le |G_n(D)|\le |G(D^+_\delta)|.
\end{equation}
As $\delta\to 0^+$, the two bounds tend to $|G(D)|$ and
$|G(\overline D)|$, respectively. Since $G$ is locally Lipschitz,
$|G(\partial D)|=0$, so the two limits agree.

To prove the volume formula for Borel sets, it suffices to check
it on open rectangles whose closures lie in $\Omega_t$, since these
rectangles determine a locally finite Borel measure on $\Omega_t$.
The same continuity argument applies to a rectangle if we move each
face inward or outward by $\delta$ to form $D^\pm_\delta$.

For a bounded open rectangle $D$ with $\overline D\subset\Omega_t$,
choose a compact neighborhood in $U$ of the trajectories from
$\overline D$ up to time $t$. For small
$\varepsilon$, convolution on this neighborhood uses only values
in $U$, so the mollifications $\psi_\varepsilon$ converge uniformly
to $\psi$ there and satisfy
$\diver\psi_\varepsilon=\rho_\varepsilon*(\diver_w\psi)=\theta$.
Let $L$ be a Lipschitz constant for $\psi$ on this neighborhood.
Until a trajectory leaves it, Gronwall's inequality bounds the error
by $te^{Lt}\|\psi_\varepsilon-\psi\|_\infty$, where we take the norm
on the same neighborhood. This bound tends to zero, so for small
$\varepsilon$ no trajectory leaves and the flows converge uniformly
on $\overline D$. Since these flow maps are locally Lipschitz homeomorphisms,
the continuity just proved for rectangles and Liouville's formula give
\begin{equation}\label{eq:app-volume-scaling}
 |\phi_\psi^t(D)|
 =\lim_{\varepsilon\to 0^+}|\phi_{\psi_\varepsilon}^t(D)|
 =\lim_{\varepsilon\to 0^+}\int_D
     \det D\phi_{\psi_\varepsilon}^t(x)\,\mathrm dx
 =e^{\theta t}|D|.
\end{equation}
Thus the locally finite Borel measures $E\mapsto|\phi_\psi^t(E)|$
and $E\mapsto e^{\theta t}|E|$ agree on all open rectangles compactly
contained in $\Omega_t$ and hence, by uniqueness of measures, on
every Borel subset of $\Omega_t$.
\end{proof}

\Needspace{10\baselineskip}
\subsection{Proof of Claim~\ref{clm:projective-flow} (flows of projective fields)}\label{sec:projective-flow}

\begin{restatement}
Let $g(x)=Ax+b+(a^\top x)x$ on $\R^d$, where $A\in\R^{d\times d}$ and
$a,b\in\R^d$. For $t\ge0$, its flow map on the set of initial points whose
solutions exist through time $t$ is
\begin{equation}\label{eq:app-projective-flow}
 \phi_g^t(x)=\frac{B_tx+c_t}{r_t^\top x+s_t},\qquad
 e^{tM}=\begin{pmatrix}B_t&c_t\\r_t^\top&s_t\end{pmatrix},
 \qquad M=\begin{pmatrix}A&b\\-a^\top&0\end{pmatrix}.
\end{equation}
Here $B_t\in\R^{d\times d}$, $c_t,r_t\in\R^d$, and $s_t\in\R$ are the blocks
of $e^{tM}$, and the denominator is nonzero on the flow domain.
\end{restatement}

\begin{proof}
Let $y(u)=\phi_g^u(x)$ for $0\le u\le t$. To obtain a linear
equation, we multiply $y$ by a scalar function $\zeta$ and use
the extra term $\dot\zeta\,y$ in the product rule to cancel the
contribution of $(a^\top y)y$. For this purpose, we choose
$\dot\zeta=-(a^\top y)\zeta$ with $\zeta(0)=1$, that is, we set
\begin{equation}\label{eq:app-homogeneous-variables}
 \zeta(u)=\exp\left(-\int_0^u a^\top y(v)\,\mathrm dv\right),
 \qquad \xi(u)=\zeta(u)y(u).
\end{equation}
Differentiating, we obtain
\begin{equation}\label{eq:app-lifted-system}
 \dot\zeta=-a^\top\xi,\qquad
 \dot\xi=\dot\zeta\,y+\zeta g(y)=A\xi+b\zeta.
\end{equation}
Thus $(\xi,\zeta)$ solves the linear system with matrix $M$ and initial
condition $(x,1)$, so $\xi(t)=B_tx+c_t$ and
$\zeta(t)=r_t^\top x+s_t$. Since $\zeta(t)>0$ by construction, dividing
$\xi(t)$ by $\zeta(t)$ gives the stated formula for $y(t)$.
\end{proof}

\Needspace{10\baselineskip}
\subsection{Proof of Claim~\ref{clm:quadratic-radial} (extracting a radial field)}\label{sec:quadratic-radial}

\begin{restatement}
Let $d\ge2$ and let $\mathcal F$ contain all affine fields on $\R^d$.
Suppose that $Q_1$ is a homogeneous quadratic field on $\R^d$ with
$\diver Q_1\not\equiv0$ and $\pm Q_1\in\mathcal S(\mathcal F)$.
Then $\pm R_1\in\mathcal S(\mathcal F)$, where $R_1(x)=x_1x$.
\end{restatement}

\begin{proof}
Since $\diver Q_1$ is a nonzero linear form, let us write
$\diver Q_1(x)=a^\top x$ and choose $j$ with $a_j\ne0$. If we can
obtain the radial field $R(x)=(a^\top x)x$, we need only one more
Lie bracket to obtain $R_1$, since it is easy to check that
$[x_1e_j,R]=a_jR_1$.

To see how to obtain $R$ from $Q_1$, let us write $Q_1=(q_1,\ldots,q_d)$
and note that $R(x)=(\diver Q_1(x))x$ is the sum of
$x_i(\partial_jq_j)e_i$ over $i,j$. If we put $L_{ij}(x)=x_ie_j$,
then $[L_{ji},Q_1]=x_j\partial_iQ_1-q_je_i$, so we already have
the term $-q_je_i$ to which we want to apply $x_i\partial_j$.
Taking another bracket with $L_{ij}$ does precisely this and gives
\begin{equation}\label{eq:app-double-bracket}
 \begin{aligned}
 \relax [L_{ij},[L_{ji},Q_1]]
 &=x_i\partial_iQ_1+x_ix_j\partial_j\partial_iQ_1+q_je_j\\
 &\quad-x_i(\partial_jq_j)e_i-x_j(\partial_iq_i)e_j.
 \end{aligned}
\end{equation}
When we sum over $i,j$, each of the last two terms gives $-R$,
while the first three give $2dQ_1$, $2Q_1$, and $dQ_1$, respectively,
by the homogeneity of $Q_1$. Thus
\begin{equation}\label{eq:app-quadratic-divergence-extraction}
 \sum_{i,j=1}^d[L_{ij},[L_{ji},Q_1]]
 =(3d+2)Q_1-2R.
\end{equation}
Since $\mathcal F$ contains all linear fields, it follows from
Lemma~\ref{lem:closure}(\ref{item:closure-sums})--(\ref{item:closure-brackets})
that $\pm R\in\mathcal S(\mathcal F)$
and hence $\pm R_1\in\mathcal S(\mathcal F)$.
\end{proof}

\Needspace{10\baselineskip}
\subsection{Proof of Claim~\ref{clm:quadratic-shear} (extracting shear fields)}\label{sec:quadratic-shear}

\begin{restatement}
Let $d\ge2$ and let $\mathcal F$ contain all affine fields on $\R^d$.
Suppose that $Q_2$ is a homogeneous quadratic field on $\R^d$ with
$\pm Q_2\in\mathcal S(\mathcal F)$ and that $Q_2$ is not of the form
$(a^\top x)x$ for any $a\in\R^d$. Then $\pm S_k\in\mathcal S(\mathcal F)$
for $k=2,\ldots,d$, where $S_k(x)=x_1^2e_k$.
\end{restatement}

\begin{proof}
For a fixed $k\in\{2,\ldots,d\}$, let us first observe that if
$Q_2(e_1)=e_k$, then by homogeneity
$Q_2(x_1e_1)=x_1^2e_k=S_k(x)$. This suggests that we first choose
coordinates so that $Q_2(e_1)=e_k$ and then let all but the first
coordinate of the input tend to zero.

Since $Q_2$ is nonradial, we can choose a vector $p$ such that
$p$ and $Q_2(p)$ are linearly independent. Otherwise,
the components $q_i$ of $Q_2$ would satisfy $x_iq_j=x_jq_i$ for all
$i,j$, so that $q_i(x)=x_i\ell(x)$ for a common linear form $\ell$,
a contradiction. We can therefore choose $A\in GL^+(d)$ with $Ae_1=p$
and $Ae_k=\sigma Q_2(p)$, where the sign $\sigma\in\{1,-1\}$ allows
us to keep $\det A>0$ even when $d=2$. By Lemma~\ref{lem:closure}(\ref{item:closure-affine}), we may replace $Q_2$ by $x\mapsto\sigma A^{-1}Q_2(Ax)$,
which maps $e_1$ to $e_k$.

To recover $Q_2(x_1e_1)$ from $Q_2(x)$, let us take $B_\varepsilon=\operatorname{diag}(1,\varepsilon,\ldots,\varepsilon)$.
Then $B_\varepsilon x\to x_1e_1$, but in changing coordinates we
must also apply $B_\varepsilon^{-1}$ to the output. Since $k\ne1$,
the $k$th component picks up a factor of $\varepsilon^{-1}$, which
we cancel by multiplying the field by $\varepsilon$. Thus we obtain,
uniformly on compact sets,
\begin{equation}\label{eq:app-shear-limit}
 \varepsilon B_\varepsilon^{-1}Q_2(B_\varepsilon x)
 =\operatorname{diag}(\varepsilon,1,\ldots,1)
 Q_2(x_1,\varepsilon x_2,\ldots,\varepsilon x_d)
 \longrightarrow x_1^2e_k=S_k(x)
 \quad(\varepsilon\to 0^+).
\end{equation}
By Lemma~\ref{lem:closure}(\ref{item:closure-sums}) and~(\ref{item:closure-affine}), both signs of
the field on the left belong to
$\mathcal S(\mathcal F)$, so part~(\ref{item:closure-limit}) gives $\pm S_k\in\mathcal S(\mathcal F)$.
\end{proof}

\Needspace{10\baselineskip}
\subsection{Proof of Claim~\ref{clm:all-radial} (quadratic Taylor terms of projective fields)}\label{sec:all-radial}

\begin{restatement}
Let $d\ge2$, let $V\subset\R^d$ be a connected open set, and let
$h\in C^3(V,\R^d)$. At each $b\in V$, write
$Q_b(x)=\tfrac12D^2h(b)(x,x)$ for the quadratic term in the Taylor
expansion of $h(b+x)$ at $x=0$. Then $h$ has the form
\begin{equation}\label{eq:app-projective-field}
 h(x)=Ax+c+(a^\top x)x,\qquad x\in V,
\end{equation}
for some fixed $A\in\R^{d\times d}$ and $a,c\in\R^d$ if and only if
every $Q_b$ is radial. Here radial means that $Q_b(x)=(a(b)^\top x)x$
for some vector $a(b)$, which may initially depend on $b$.
\end{restatement}

\begin{proof}
If $h$ has the stated form, then expanding at $b$ gives
\begin{equation}\label{eq:app-projective-expansion}
 h(b+x)=h(b)+Ax+(a^\top b)x+(a^\top x)b+(a^\top x)x.
\end{equation}
Since only the last term is quadratic in $x$, we have
$Q_b(x)=(a^\top x)x$ at every $b\in V$.

Conversely, suppose that $Q_b(x)=(a(b)^\top x)x$ at every $b$.
It suffices to show that $a(b)$ is independent of $b$, since
if $a(b)=a_0$ for all $b\in V$, then $h(x)-(a_0^\top x)x$ has zero
second derivative everywhere in $V$ and is therefore affine.

To find $a(b)$, let us compute the divergence of $Q_b$ with respect
to $x$ in two ways. Using the radial form, we obtain
\begin{equation}\label{eq:app-radial-divergence}
 \diver_x Q_b(x)
 =\sum_{k=1}^d\bigl(a_k(b)x_k+a(b)^\top x\bigr)
 =(d+1)a(b)^\top x.
\end{equation}
On the other hand, differentiating the Taylor term and using the
symmetry of the second derivatives gives
\begin{equation}\label{eq:app-taylor-divergence}
 \diver_x Q_b(x)
 =\sum_{k,j=1}^d\partial_k\partial_j h_k(b)x_j
 =\nabla(\diver h)(b)^\top x.
\end{equation}
Since these expressions agree for every $x$, we have
$a(b)=\nabla(\diver h)(b)/(d+1)$. In particular, $a$ is $C^1$, and
$\partial_i a_j=\partial_j a_i$ because $a$ is a gradient field.

To show that all these derivatives vanish, we first differentiate $(Q_b(x))_k=(a(b)^\top x)x_k$ with respect to $x_i$
and $x_j$ to obtain
\begin{equation}\label{eq:radial-hessian}
 \partial_i\partial_j h_k(b)
 =\delta_{ki}a_j(b)+\delta_{kj}a_i(b).
\end{equation}
We now differentiate with respect to the base point $b$ and suppress
the argument $b$ for brevity. Fix $i$ and choose $j\ne i$, which is
possible since $d\ge2$. For the $j$th component,
\eqref{eq:radial-hessian} gives $\partial_i\partial_j h_j=a_i$
and $\partial_i^2h_j=0$. Since $h$ is $C^3$, we can interchange the
order of differentiation to obtain
\begin{equation}\label{eq:app-diagonal-derivative}
 \partial_i a_i
 =\partial_i(\partial_i\partial_j h_j)
 =\partial_j(\partial_i^2h_j)=0.
\end{equation}
For the $i$th component, \eqref{eq:radial-hessian} gives
$\partial_i^2h_i=2a_i$ and $\partial_j\partial_i h_i=a_j$.
Interchanging derivatives once more yields
\begin{equation}\label{eq:app-off-diagonal-derivative}
 2\partial_j a_i
 =\partial_j(\partial_i^2h_i)
 =\partial_i(\partial_j\partial_i h_i)
 =\partial_i a_j.
\end{equation}
Since $\partial_i a_j=\partial_j a_i$, we obtain $\partial_j a_i=0$.
Thus $Da=0$ on $V$, and since $V$ is connected, $a(b)$ is a
constant vector $a_0$. As we saw above, subtracting $(a_0^\top x)x$ from
$h(x)$ now gives an affine field, as desired.
\end{proof}

\Needspace{10\baselineskip}
\subsection{Proof of Claim~\ref{clm:multichannel-linear} (linear fields with multiple channels)}\label{sec:multichannel-linear}

\begin{restatement}
Consider an $H\times W$ grid with $N=HW\ge2$ pixels and $c\ge2$
channels per pixel. For an odd kernel size $k\ge3$, define the
elementary kernels by
\begin{equation}\label{eq:app-elementary-kernels}
 (K_{(p,q,a,b)}z)_{h,w,r}=\delta_{ra}\,\widetilde z_{h+p,w+q,b},
 \qquad |p|,|q|\le(k-1)/2,\quad 1\le a,b\le c,
\end{equation}
where $\widetilde z$ extends the image by zero outside the grid.
Then the fields $z\mapsto K_{(p,q,a,b)}z$ generate every linear field on $\R^{Nc}$ by
real linear combinations and Lie brackets.
\end{restatement}

\begin{proof}
To generate all the matrix units, we will show how to copy the
value at any input coordinate to any output coordinate while setting
all other outputs to zero.
Since the vector-field bracket of $Az$ and $Bz$ is $(BA-AB)z$, we can
work with matrix commutators $[A,B]_{\rm mat}=AB-BA$ and reverse the
sign as needed.

\emph{Isolating a pixel by spatial shifts.}
If we first ignore the channel index, it is easy to see how zero
padding allows us to obtain any spatial matrix unit as a product
of shifts.
In fact, since $k\ge3$, we can shift an image up
by $H-1$ pixels and left by $W-1$ pixels, one pixel at a time.
Only the value from the lower right corner remains, now at the upper
left corner. Thus we can first move any given pixel to the lower right
corner, apply these shifts and then move the surviving value to any
desired pixel, as shown in Figure~\ref{fig:pixel-shifts}.

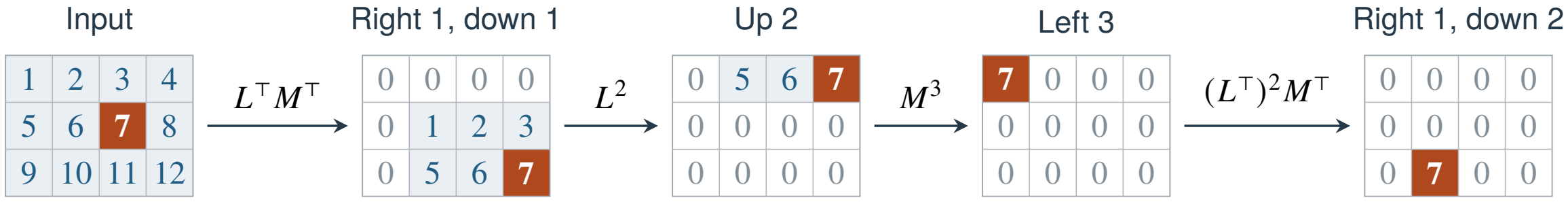
\begin{figure}[!htb]
\centering
\begin{tikzpicture}[
    x=1pt,y=1pt,font=\footnotesize,
    shift arrow/.style={-{Stealth[length=4pt,width=4pt]},draw=volink,line width=.65pt}]
  \newcommand{\pixelgrid}[3]{\begin{scope}[xshift=#1pt]
      \node[font=\footnotesize\sffamily,text=volink] at (0,29) {#2};
      \foreach \val [count=\j from 0] in {#3} {
        \pgfmathsetmacro{\xx}{13*(mod(\j,4)-1.5)}
        \pgfmathsetmacro{\yy}{13*(1-floor(\j/4))}
        \begin{scope}[shift={(\xx,\yy)}]
          \ifnum\val=0
            \node[text=volink!57] at (0,0) {0};
          \else
            \ifnum\val=7
              \fill[volred] (-6.5,-6.5) rectangle (6.5,6.5);
              \node[white,font=\footnotesize\bfseries] at (0,0) {7};
            \else
              \fill[volblue!10] (-6.5,-6.5) rectangle (6.5,6.5);
              \node[text=volblue] at (0,0) {\val};
            \fi
          \fi
        \end{scope}
      }
      \draw[volink!45,line width=.35pt] (-26,-19.5) rectangle (26,19.5);
      \foreach \u in {-13,0,13} \draw[volink!35,line width=.3pt] (\u,-19.5)--(\u,19.5);
      \foreach \v in {-6.5,6.5} \draw[volink!35,line width=.3pt] (-26,\v)--(26,\v);
    \end{scope}}
  \pixelgrid{0}{Input}           {1,2,3,4, 5,6,7,8, 9,10,11,12}
  \pixelgrid{99}{Right 1, down 1}{0,0,0,0, 0,1,2,3, 0,5,6,7}
  \pixelgrid{185}{Up 2}          {0,5,6,7, 0,0,0,0, 0,0,0,0}
  \pixelgrid{271}{Left 3}        {7,0,0,0, 0,0,0,0, 0,0,0,0}
  \pixelgrid{377}{Right 1, down 2}{0,0,0,0, 0,0,0,0, 0,7,0,0}
  \draw[shift arrow] (30,0)  -- node[above=1pt] {$L^\top M^\top$} (69,0);
  \draw[shift arrow] (129,0) -- node[above=1pt] {$L^2$} (155,0);
  \draw[shift arrow] (215,0) -- node[above=1pt] {$M^3$} (241,0);
  \draw[shift arrow] (301,0) -- node[above=1pt] {$(L^\top)^2M^\top$} (347,0);
\end{tikzpicture}
\caption{Zero-padded shifts copy the value $7$ from $(2,3)$ to $(3,2)$
and set all other entries to zero.}
\label{fig:pixel-shifts}
\end{figure}

More precisely, if $L$ and $M$ denote the upward and leftward unit
shifts on an $H\times W$ grid, respectively, then the two middle
steps in Figure~\ref{fig:pixel-shifts} give
\begin{equation}\label{eq:app-corner-shift}
 P=M^{W-1}L^{H-1}=e_{1,1}e_{H,W}^\top,
\end{equation}
where $e_{h,w}$ is the image with a single unit entry at $(h,w)$.
Since $L^\top$ and $M^\top$ shift the image down and to the right,
respectively, the entire operation from $(h',w')$ to $(h,w)$ is
\begin{equation}\label{eq:app-spatial-units}
 (L^\top)^{h-1}(M^\top)^{w-1}P
 (L^\top)^{H-h'}(M^\top)^{W-w'}
 =e_{h,w}e_{h',w'}^\top.
\end{equation}
The same formulas hold for a single row or column.

\emph{Realizing products by commutators.}
To form these products one shift at a time, we need to obtain $BT$
from $B$ and a shift $T$. A commutator gives $BT-TB$, so we use
two distinct channels to make the second term vanish.
We order the entries by pixel and then by channel. For each
$T\in\{I_N,L,M,L^\top,M^\top\}$, the kernel $T\otimes E_{ab}$ shifts
channel $b$ by $T$ and writes the result into channel $a$, where
$E_{ab}=e_ae_b^\top$. If we choose $a\ne b$, then for any spatial
matrix $B$ we obtain
\begin{equation}\label{eq:app-channel-product}
 \begin{aligned}
 {}[B\otimes E_{ab},T\otimes E_{bb}]_{\rm mat}
 &=BT\otimes E_{ab}E_{bb}-TB\otimes E_{bb}E_{ab}\\
 &=BT\otimes E_{ab}.
 \end{aligned}
\end{equation}
Indeed, $E_{ab}E_{bb}=E_{ab}$ and $E_{bb}E_{ab}=0$.
Starting with $I_N\otimes E_{ab}$, we can thus append one shift
at a time by taking successive commutators and obtain all matrix
units between distinct channels by \eqref{eq:app-spatial-units}.

\emph{Recovering the remaining matrix units.}
Let $F_{\mu\nu}$ send coordinate $\nu$ to coordinate $\mu$ and set all
other outputs to zero, where each index specifies both a pixel and a
channel. If $\mu$ and $\nu$ are distinct coordinates in the same channel,
we first move the value at $\nu$ to a coordinate $\kappa$ in
another channel and then move it from $\kappa$ to $\mu$.
Both operations are available by \eqref{eq:app-channel-product}.
If we reverse the order, the product is zero because the first
operation leaves a value only at $\mu$ and the second reads
$\nu$, where $\mu\ne\nu$. Thus
\begin{equation}\label{eq:app-channel-bridge}
 [F_{\mu\kappa},F_{\kappa\nu}]_{\rm mat}=F_{\mu\nu}.
\end{equation}
We now have all the off-diagonal units. For the diagonal entries,
taking a commutator with the reverse unit gives
\begin{equation}\label{eq:app-diagonal-difference}
 [F_{\mu\nu},F_{\nu\mu}]_{\rm mat}=F_{\mu\mu}-F_{\nu\nu},
 \qquad \mu\ne\nu.
\end{equation}
To obtain $F_{\mu\mu}$ itself, we sum these differences over
$\nu\ne\mu$ and use the central kernels to form
$I_{Nc}=\sum_{a=1}^c I_N\otimes E_{aa}$. This gives
\begin{equation}\label{eq:app-channel-diagonal}
 F_{\mu\mu}=\frac{1}{Nc}
 \left(I_{Nc}+\sum_{\nu\ne\mu}(F_{\mu\mu}-F_{\nu\nu})\right).
\end{equation}
The matrix units span all real $Nc\times Nc$ matrices, as required.
\end{proof}

\Needspace{10\baselineskip}
\subsection{Proof of Claim~\ref{clm:single-channel-affine} (affine fields with one channel)}\label{sec:single-channel-affine}

\begin{restatement}
Let $N=HW\ge2$ and identify a single-channel $H\times W$ image with a
vector $z\in\R^N$. Let $\mathcal F_{\rm conv}$ consist of the fields
$z\mapsto Az+\beta\mathbf1_N$, where $A$ is a zero-padded convolution
with an arbitrary $k\times k$ kernel, $k\ge3$ odd, and $\beta\in\R$.
Here $\mathbf1_N$ is the vector of ones. Together with the field
$Q(z)=(z_1^2,\ldots,z_N^2)$, these fields generate every affine field
on $\R^N$ by real linear combinations and Lie brackets.
\end{restatement}

\begin{proof}
With only one channel, we can no longer use the argument in
Claim~\ref{clm:multichannel-linear}. To see why we introduce $Q$, let us
first consider a $1\times3$ grid with $3\times3$ kernels, where
each convolution matrix is a linear combination of $I_3$, the left
shift $J$, and the right shift $J^\top$. With
$[A,B]_{\rm mat}=AB-BA$, direct multiplication gives
\begin{equation}\label{eq:app-single-row-brackets}
 D_*=[J,J^\top]_{\rm mat}=\operatorname{diag}(1,0,-1),\qquad
 [D_*,J]_{\rm mat}=J,\qquad [D_*,J^\top]_{\rm mat}=-J^\top.
\end{equation}
Thus the four-dimensional span of $I_3,J,J^\top,D_*$ is already closed
under commutators. Brackets with constant fields give only constant
fields, so the affine controls alone cannot generate all nine matrix
units in this example.

On a general grid, the bias adds the same value to every pixel,
but we can use zero padding to add it to just one pixel and then
use $Q$ to obtain the corresponding diagonal matrix unit.

\emph{Generating all constant fields.}
Since $k\ge3$, we can use the upward and leftward unit shifts
$L$ and $M$ with zero padding, as well as their transposes.
For a constant vector $b$, the convention $[u,v]=Dv\,u-Du\,v$ gives
\begin{equation}\label{eq:app-constant-bracket}
 [Az,b]=-Ab.
\end{equation}
We can therefore apply a sequence of shifts to $\mathbf1_N$ by taking
successive brackets and correcting the signs.
If we write $e_{h,w}$ for the image with a single unit entry at
$(h,w)$, then shifting the all-ones image up and left until only
one entry survives gives
\begin{equation}\label{eq:app-broadcast-shifts}
 L^{H-1}M^{W-1}\mathbf1_N=e_{1,1},\qquad
 (L^\top)^{h-1}(M^\top)^{w-1}e_{1,1}=e_{h,w}.
\end{equation}
Thus we obtain every constant coordinate field, even when the grid
has only one row or column.

\emph{Selecting one pixel.}
Number the pixels from $1$ to $N$ and put $E_{ij}=e_ie_j^\top$.
Since we have $e_i$, we can now differentiate $Q$ in the direction
$e_i$ by taking the bracket of $e_i$ with $Q$, so that only the
$i$th component survives. Indeed,
\begin{equation}\label{eq:app-square-bracket}
 [e_i,Q](z)=DQ(z)e_i=2z_i e_i=2E_{ii}z.
\end{equation}
We thus obtain all the diagonal linear fields.

\emph{Connecting pixels.}
For the remaining linear fields, we work with matrix commutators,
since $[Az,Bz]=-[A,B]_{\rm mat}z$.
To copy the value at pixel $j$ to a neighboring pixel $i$, we can
choose a shift $T$ with $T_{ij}=1$, but this shift moves the other
pixels as well. To keep only the entry $(i,j)$,
we use the diagonal units at $i$ and $j$. Since $T_{ji}=0$ and
$E_{ii}E_{jj}=E_{jj}E_{ii}=0$, two commutators give
\begin{equation}\label{eq:app-isolate-edge}
 \begin{aligned}
 {}[E_{ii},[T,E_{jj}]_{\rm mat}]_{\rm mat}
 &=E_{ii}TE_{jj}+E_{jj}TE_{ii}\\
 &=T_{ij}E_{ij}+T_{ji}E_{ji}=E_{ij}.
 \end{aligned}
\end{equation}
Using the opposite shift gives $E_{ji}$.

To connect two distinct pixels $i,j$, take a path of neighboring
pixels $i=i_0,i_1,\ldots,i_\ell=j$ with no repeated vertices.
Since we have the matrix unit for each step, we can go from
$E_{i_0i_{r-1}}$ to the next unit along the path by taking
\begin{equation}\label{eq:app-grid-path}
 [E_{i_0i_{r-1}},E_{i_{r-1}i_r}]_{\rm mat}=E_{i_0i_r},
 \qquad 2\le r\le\ell.
\end{equation}
Here the reverse product is zero since $i_r\ne i_0$. Induction gives
$E_{ij}$ for every ordered pair of distinct pixels. Together with
\eqref{eq:app-square-bracket} and the constant fields from
\eqref{eq:app-broadcast-shifts}, these linear fields span all affine fields.
\end{proof}

\Needspace{10\baselineskip}
\subsection{Proof of Claim~\ref{clm:gradient-affine} (gradient fields with constant weak divergence)}\label{sec:gradient-affine}

\begin{restatement}
Let $F\in C^1(\R^d)$ and suppose that $\psi=\nabla F$ is globally
Lipschitz. Then $\diver_w\psi$ is constant if and only if $\psi$ is
affine.
\end{restatement}

\begin{proof}
For an affine field $x\mapsto Ax+b$, the divergence is simply
$\operatorname{tr}A$. Conversely, suppose $\diver_w\psi=\theta$ almost
everywhere. Since $\psi$ is globally Lipschitz, its first derivatives are
bounded almost everywhere, so we can use Liouville's theorem to
show that they are constant once we know that they are harmonic.
For this purpose, let us first show that each component of $\psi$
is harmonic.
Since $\psi=\nabla F$, we have $\partial_i\psi_j=\partial_j\psi_i$
in the sense of distributions. Thus, for each $j$,
\begin{equation}\label{eq:app-harmonic-component}
 \Delta\psi_j
 =\sum_{i=1}^d\partial_i(\partial_j\psi_i)
 =\partial_j\left(\sum_{i=1}^d\partial_i\psi_i\right)
 =\partial_j\theta=0.
\end{equation}
By Weyl's lemma, the continuous function $\psi_j$ is smooth and
harmonic on $\R^d$.

By Liouville's theorem, each $\partial_i\psi_j$ is constant
because it is both bounded and harmonic, so $\psi$ is affine.
\end{proof}

\Needspace{10\baselineskip}
\subsection{Proof of Claim~\ref{clm:moreau-resolvent} (the implicit step for a Moreau envelope)}\label{sec:moreau-resolvent}

\begin{restatement}
Let $R:\R^d\to(-\infty,+\infty]$ be proper, lower semicontinuous, and
convex. For $s>0$, define the Moreau envelope $e_s R$ and the proximal
map $P_s=\prox_{sR}$ by
\begin{equation}\label{eq:app-moreau-definitions}
 e_s R(y)=\min_{v\in\R^d}\left\{R(v)+\frac{\|v-y\|^2}{2s}\right\},
 \qquad
 P_s(y)=\underset{v\in\R^d}{\arg\min}
 \left\{R(v)+\frac{\|v-y\|^2}{2s}\right\}.
\end{equation}
For $\mu>0$, let $\psi_\mu=-\nabla e_\mu R=(P_\mu-\mathrm{id})/\mu$.
Then for every $\tau>0$,
\begin{equation}\label{eq:app-moreau-resolvent}
 (\mathrm{id}-\tau\psi_\mu)^{-1}
 =\frac{\mu}{\mu+\tau}\,\mathrm{id}
  +\frac{\tau}{\mu+\tau}\,P_{\mu+\tau}.
\end{equation}
For fixed $\tau>0$, the left-hand side converges to $P_\tau$ uniformly
on compact sets as $\mu\to 0^+$.
\end{restatement}

\begin{proof}
To see why the parameter $\mu+\tau$ appears in
\eqref{eq:app-moreau-resolvent}, let us fix $y$, suppose that
$x=y+\tau\psi_\mu(x)$, and set $p=P_\mu(x)$. By the definition of
$\psi_\mu$ and the optimality condition for $p$, we have
\begin{equation}\label{eq:app-moreau-step}
 y=x+\tau a,\qquad x=p+\mu a,\qquad a\in\partial R(p),
\end{equation}
where $\partial R$ is the convex subdifferential.
Since $y-x$ and $x-p$ are multiples of the same vector $a$, adding
them gives $y=p+(\mu+\tau)a$, so $p=P_{\mu+\tau}(y)$. Conversely, this choice of
$p$ determines $a=(y-p)/(\mu+\tau)$ and $x=p+\mu a$ uniquely, and
they satisfy \eqref{eq:app-moreau-step}. Substituting for $a$ gives
\eqref{eq:app-moreau-resolvent}.

To estimate the difference between $x$ and $q=P_\tau(y)$, let us
write $b=(y-q)/\tau\in\partial R(q)$ and use the identity
$x-q=\tau(b-a)$ together with the monotonicity of $\partial R$.
Indeed, $\langle a-b,p-q\rangle\ge0$, so
$\langle x-q,p-q\rangle\le0$. Substituting $p=x-\mu a$ and then
$a=(y-x)/\tau$, we obtain
\begin{equation}\label{eq:app-moreau-error}
 \|x-q\|^2\le\mu\langle x-q,a\rangle
 =\frac{\mu}{\tau}\bigl(\langle x-q,y-q\rangle-\|x-q\|^2\bigr).
\end{equation}
Moving the squared norm to the left and applying Cauchy--Schwarz gives
\begin{equation}\label{eq:app-moreau-rate}
 \|x-P_\tau(y)\|\le\frac{\mu}{\mu+\tau}\|y-P_\tau(y)\|.
\end{equation}
The proximal map $P_\tau$ is nonexpansive, so the last norm is bounded
on each compact set of inputs, which proves the asserted uniform
convergence.
\end{proof}

\end{appendices}

\AddToHook{cmd/thebibliography/after}{%
  \addcontentsline{toc}{section}{\refname}%
  \small\raggedright}
\bibliographystyle{abbrvurl}
\bibliography{references}

\begin{thebibliography}{10}

\bibitem{adler2018learned}
J.~Adler and O.~{\"O}ktem.
\newblock {Learned Primal-Dual Reconstruction}.
\newblock {\em IEEE Transactions on Medical Imaging}, 37(6):1322--1332, 2018.
\newblock \href {https://doi.org/10.1109/TMI.2018.2799231}
  {\path{doi:10.1109/TMI.2018.2799231}}.

\bibitem{agrachev2016}
A.~Agrachev, Y.~Baryshnikov, and A.~Sarychev.
\newblock {Ensemble Controllability by Lie Algebraic Methods}.
\newblock {\em ESAIM: Control, Optimisation and Calculus of Variations},
  22(4):921--938, 2016.
\newblock \href {https://doi.org/10.1051/cocv/2016029}
  {\path{doi:10.1051/cocv/2016029}}.

\bibitem{agrachev2020}
A.~Agrachev and A.~Sarychev.
\newblock {Control in the Spaces of Ensembles of Points}.
\newblock {\em SIAM Journal on Control and Optimization}, 58(3):1579--1596,
  2020.
\newblock \href {https://doi.org/10.1137/19M1273049}
  {\path{doi:10.1137/19M1273049}}.

\bibitem{agrachev2022}
A.~Agrachev and A.~Sarychev.
\newblock {Control on the Manifolds of Mappings with a View to the Deep
  Learning}.
\newblock {\em Journal of Dynamical and Control Systems}, 28(4):989--1008,
  2022.
\newblock \href {https://doi.org/10.1007/s10883-021-09561-2}
  {\path{doi:10.1007/s10883-021-09561-2}}.

\bibitem{agrachev2010}
A.~A. Agrachev and M.~Caponigro.
\newblock {Dynamics Control by a Time-Varying Feedback}.
\newblock {\em Journal of Dynamical and Control Systems}, 16(2):149--162, 2010.
\newblock \href {https://doi.org/10.1007/s10883-010-9087-7}
  {\path{doi:10.1007/s10883-010-9087-7}}.

\bibitem{alvarezlopez2024interplay}
A.~{\'A}lvarez-L{\'o}pez, A.~H. Slimane, and E.~Zuazua.
\newblock {Interplay between depth and width for interpolation in neural ODEs}.
\newblock {\em Neural Networks}, 180, 2024.
\newblock Article~106640.
\newblock \href {https://doi.org/10.1016/j.neunet.2024.106640}
  {\path{doi:10.1016/j.neunet.2024.106640}}.

\bibitem{bao2023cnn}
C.~Bao, Q.~Li, Z.~Shen, C.~Tai, L.~Wu, and X.~Xiang.
\newblock {Approximation Analysis of Convolutional Neural Networks}.
\newblock {\em East Asian Journal on Applied Mathematics}, 13(3):524--549,
  2023.
\newblock \href {https://doi.org/10.4208/eajam.2022-270.070123}
  {\path{doi:10.4208/eajam.2022-270.070123}}.

\bibitem{bauschke2017convex}
H.~H. Bauschke and P.~L. Combettes.
\newblock {\em Convex Analysis and Monotone Operator Theory in Hilbert Spaces}.
\newblock Springer, second edition, 2017.
\newblock \href {https://doi.org/10.1007/978-3-319-48311-5}
  {\path{doi:10.1007/978-3-319-48311-5}}.

\bibitem{boniver2001}
F.~Boniver and P.~Mathonet.
\newblock {Maximal Subalgebras of Vector Fields for Equivariant Quantizations}.
\newblock {\em Journal of Mathematical Physics}, 42(2):582--589, 2001.
\newblock \href {https://doi.org/10.1063/1.1332782}
  {\path{doi:10.1063/1.1332782}}.

\bibitem{breniergangbo}
Y.~Brenier and W.~Gangbo.
\newblock {$L^p$ Approximation of Maps by Diffeomorphisms}.
\newblock {\em Calculus of Variations and Partial Differential Equations},
  16(2):147--164, 2003.
\newblock \href {https://doi.org/10.1007/s005260100144}
  {\path{doi:10.1007/s005260100144}}.

\bibitem{cai2023width}
Y.~Cai.
\newblock {Achieve the Minimum Width of Neural Networks for Universal
  Approximation}.
\newblock In {\em International Conference on Learning Representations}, 2023.
\newblock URL: \url{https://iclr.cc/virtual/2023/poster/12225}.

\bibitem{cai2024vocabulary}
Y.~Cai.
\newblock {Vocabulary for Universal Approximation: A Linguistic Perspective of
  Mapping Compositions}.
\newblock In {\em Proceedings of the 41st International Conference on Machine
  Learning}, volume 235 of {\em Proceedings of Machine Learning Research},
  pages 5189--5208, 2024.
\newblock URL: \url{https://proceedings.mlr.press/v235/cai24a.html}.

\bibitem{cai2025}
Y.~Cai and Y.~Duan.
\newblock {Achieving Universal Approximation and Universal Interpolation via
  Nonlinearity of Control Families}.
\newblock arXiv preprint, 2025.
\newblock URL: \url{https://arxiv.org/abs/2510.03676v1}.

\bibitem{chen2018node}
R.~T.~Q. Chen, Y.~Rubanova, J.~Bettencourt, and D.~K. Duvenaud.
\newblock {Neural Ordinary Differential Equations}.
\newblock In {\em Advances in Neural Information Processing Systems},
  volume~31, 2018.
\newblock URL:
  \url{https://proceedings.neurips.cc/paper/2018/hash/69386f6bb1dfed68692a24c8686939b9-Abstract.html}.

\bibitem{chen2026neuralflow}
S.~Chen, J.~He, and X.-C. Tai.
\newblock {Neural Flow Operators can Approximate any Operator: Abstract
  Frameworks and Universal Approximations}.
\newblock arXiv preprint, 2026.
\newblock URL: \url{https://arxiv.org/abs/2605.22557v2}.

\bibitem{cheng2025}
J.~Cheng, Q.~Li, T.~Lin, and Z.~Shen.
\newblock {Interpolation, Approximation, and Controllability of Deep Neural
  Networks}.
\newblock {\em SIAM Journal on Control and Optimization}, 63(1):625--649, 2025.
\newblock \href {https://doi.org/10.1137/23M1599744}
  {\path{doi:10.1137/23M1599744}}.

\bibitem{combettes2020vi}
P.~L. Combettes and J.-C. Pesquet.
\newblock {Deep Neural Network Structures Solving Variational Inequalities}.
\newblock {\em Set-Valued and Variational Analysis}, 28(3):491--518, 2020.
\newblock \href {https://doi.org/10.1007/s11228-019-00526-z}
  {\path{doi:10.1007/s11228-019-00526-z}}.

\bibitem{combettes2020}
P.~L. Combettes and J.-C. Pesquet.
\newblock {Lipschitz Certificates for Layered Network Structures Driven by
  Averaged Activation Operators}.
\newblock {\em SIAM Journal on Mathematics of Data Science}, 2(2):529--557,
  2020.
\newblock \href {https://doi.org/10.1137/19M1272780}
  {\path{doi:10.1137/19M1272780}}.

\bibitem{cuchiero2020}
C.~Cuchiero, M.~Larsson, and J.~Teichmann.
\newblock {Deep Neural Networks, Generic Universal Interpolation, and
  Controlled ODEs}.
\newblock {\em SIAM Journal on Mathematics of Data Science}, 2(3):901--919,
  2020.
\newblock \href {https://doi.org/10.1137/19M1284117}
  {\path{doi:10.1137/19M1284117}}.

\bibitem{duan2025}
Y.~Duan and Y.~Cai.
\newblock {A Minimal Control Family of Dynamical Systems for Universal
  Approximation}.
\newblock {\em IEEE Transactions on Automatic Control}, 70(11):7233--7244,
  2025.
\newblock \href {https://doi.org/10.1109/TAC.2025.3569123}
  {\path{doi:10.1109/TAC.2025.3569123}}.

\bibitem{duan2024vanilla}
Y.~Duan, L.~Li, G.~Ji, and Y.~Cai.
\newblock {Vanilla Feedforward Neural Networks as a Discretization of Dynamical
  Systems}.
\newblock {\em Journal of Scientific Computing}, 101(3), 2024.
\newblock Article~82.
\newblock \href {https://doi.org/10.1007/s10915-024-02710-2}
  {\path{doi:10.1007/s10915-024-02710-2}}.

\bibitem{effland2019optimal}
A.~Effland, E.~Kobler, K.~Kunisch, and T.~Pock.
\newblock {Variational Networks: An Optimal Control Approach to Early Stopping
  Variational Methods for Image Restoration}.
\newblock {\em Journal of Mathematical Imaging and Vision}, 62(3):396--416,
  2020.
\newblock \href {https://doi.org/10.1007/s10851-019-00926-8}
  {\path{doi:10.1007/s10851-019-00926-8}}.

\bibitem{elamvazhuthi2023}
K.~Elamvazhuthi, X.~Zhang, S.~Oymak, and F.~Pasqualetti.
\newblock {Learning on Manifolds: Universal Approximations Properties using
  Geometric Controllability Conditions for Neural ODEs}.
\newblock In {\em Proceedings of the 5th Annual Learning for Dynamics and
  Control Conference}, volume 211 of {\em Proceedings of Machine Learning
  Research}, pages 1--11, 2023.
\newblock URL: \url{https://proceedings.mlr.press/v211/elamvazhuthi23a.html}.

\bibitem{evans2010pde}
L.~C. Evans.
\newblock {\em Partial Differential Equations}, volume~19 of {\em Graduate
  Studies in Mathematics}.
\newblock American Mathematical Society, Providence, RI, second edition, 2010.
\newblock \href {https://doi.org/10.1090/gsm/019} {\path{doi:10.1090/gsm/019}}.

\bibitem{geshkovski2022turnpike}
B.~Geshkovski and E.~Zuazua.
\newblock {Turnpike in optimal control of PDEs, ResNets, and beyond}.
\newblock {\em Acta Numerica}, 31:135--263, 2022.
\newblock \href {https://doi.org/10.1017/S0962492922000046}
  {\path{doi:10.1017/S0962492922000046}}.

\bibitem{gregor2010learning}
K.~Gregor and Y.~LeCun.
\newblock {Learning Fast Approximations of Sparse Coding}.
\newblock In {\em Proceedings of the 27th International Conference on Machine
  Learning (ICML)}, pages 399--406, 2010.

\bibitem{grong2026}
E.~Grong and S.~Vega-Molino.
\newblock {Controllability on landmark manifolds for shapes and neural ODEs}.
\newblock {\em Mathematics of Control, Signals, and Systems}, 38(2):275--289,
  2026.
\newblock \href {https://doi.org/10.1007/s00498-026-00435-1}
  {\path{doi:10.1007/s00498-026-00435-1}}.

\bibitem{riccati2017}
A.~M. Grundland and J.~de~Lucas.
\newblock {A Lie systems approach to the Riccati hierarchy and partial
  differential equations}.
\newblock {\em Journal of Differential Equations}, 263(1):299--337, 2017.
\newblock \href {https://doi.org/10.1016/j.jde.2017.02.038}
  {\path{doi:10.1016/j.jde.2017.02.038}}.

\bibitem{he2022cnn}
J.~He, L.~Li, and J.~Xu.
\newblock {Approximation Properties of Deep ReLU CNNs}.
\newblock {\em Research in the Mathematical Sciences}, 9(3), 2022.
\newblock Article~38.
\newblock \href {https://doi.org/10.1007/s40687-022-00336-0}
  {\path{doi:10.1007/s40687-022-00336-0}}.

\bibitem{he2019mgnet}
J.~He and J.~Xu.
\newblock {MgNet: A Unified Framework of Multigrid and Convolutional Neural
  Network}.
\newblock {\em Science China Mathematics}, 62(7):1331--1354, 2019.
\newblock \href {https://doi.org/10.1007/s11425-019-9547-2}
  {\path{doi:10.1007/s11425-019-9547-2}}.

\bibitem{he2023constrained}
J.~He, J.~Xu, L.~Zhang, and J.~Zhu.
\newblock {An Interpretive Constrained Linear Model for ResNet and MgNet}.
\newblock {\em Neural Networks}, 162:384--392, 2023.
\newblock \href {https://doi.org/10.1016/j.neunet.2023.03.011}
  {\path{doi:10.1016/j.neunet.2023.03.011}}.

\bibitem{hwangkang}
G.~Hwang and M.~Kang.
\newblock {Universal approximation property of fully convolutional neural
  networks with zero padding}.
\newblock {\em Applied and Computational Harmonic Analysis}, 82, 2026.
\newblock Article~101833.
\newblock \href {https://doi.org/10.1016/j.acha.2025.101833}
  {\path{doi:10.1016/j.acha.2025.101833}}.

\bibitem{ishikawa2023}
I.~Ishikawa, T.~Teshima, K.~Tojo, K.~Oono, M.~Ikeda, and M.~Sugiyama.
\newblock {Universal Approximation Property of Invertible Neural Networks}.
\newblock {\em Journal of Machine Learning Research}, 24(287):1--68, 2023.
\newblock URL: \url{https://jmlr.org/papers/v24/22-0384.html}.

\bibitem{kobler2017variational}
E.~Kobler, T.~Klatzer, K.~Hammernik, and T.~Pock.
\newblock {Variational Networks: Connecting Variational Methods and Deep
  Learning}.
\newblock In {\em Pattern Recognition: 39th German Conference, GCPR 2017},
  volume 10496 of {\em Lecture Notes in Computer Science}, pages 281--293,
  Cham, 2017. Springer.
\newblock \href {https://doi.org/10.1007/978-3-319-66709-6_23}
  {\path{doi:10.1007/978-3-319-66709-6_23}}.

\bibitem{lecomte1999}
P.~B.~A. Lecomte and V.~Y. Ovsienko.
\newblock {Projectively Equivariant Symbol Calculus}.
\newblock {\em Letters in Mathematical Physics}, 49(3):173--196, 1999.
\newblock \href {https://doi.org/10.1023/A:1007662702470}
  {\path{doi:10.1023/A:1007662702470}}.

\bibitem{li2023width}
L.~Li, Y.~Duan, G.~Ji, and Y.~Cai.
\newblock {Minimum Width of Leaky-ReLU Neural Networks for Uniform Universal
  Approximation}.
\newblock In {\em Proceedings of the 40th International Conference on Machine
  Learning}, volume 202 of {\em Proceedings of Machine Learning Research},
  pages 19460--19470, 2023.
\newblock Corrected version,
  \href{https://arxiv.org/abs/2305.18460v3}{arXiv:2305.18460v3}, 1 February
  2024.

\bibitem{li2023dynamical}
Q.~Li, T.~Lin, and Z.~Shen.
\newblock {Deep Learning via Dynamical Systems: An Approximation Perspective}.
\newblock {\em Journal of the European Mathematical Society}, 25(5):1671--1709,
  2023.
\newblock \href {https://doi.org/10.4171/JEMS/1221}
  {\path{doi:10.4171/JEMS/1221}}.

\bibitem{li2025fcnn}
Q.~Li, T.~Lin, and Z.~Shen.
\newblock {On the Universal Approximation Property of Deep Fully Convolutional
  Neural Networks}.
\newblock {\em SIAM Journal on Mathematical Analysis}, 57(5):5275--5302, 2025.
\newblock \href {https://doi.org/10.1137/23M1570119}
  {\path{doi:10.1137/23M1570119}}.

\bibitem{li2026universal}
Z.~Li, K.~Liu, L.~Liverani, and E.~Zuazua.
\newblock {Universal Approximation of Dynamical Systems by Semiautonomous
  Neural ODEs and Applications}.
\newblock {\em SIAM Journal on Numerical Analysis}, 64(1):193--223, 2026.
\newblock \href {https://doi.org/10.1137/24M1679690}
  {\path{doi:10.1137/24M1679690}}.

\bibitem{liu2024doublewell}
H.~Liu, J.~Liu, R.~H. Chan, and X.-C. Tai.
\newblock {Double-Well Net for Image Segmentation}.
\newblock {\em Multiscale Modeling \& Simulation}, 22(4):1449--1477, 2024.
\newblock \href {https://doi.org/10.1137/24M1632103}
  {\path{doi:10.1137/24M1632103}}.

\bibitem{liu2023splitting}
H.~Liu, X.-C. Tai, and R.~Chan.
\newblock {Connections between Operator-Splitting Methods and Deep Neural
  Networks with Applications in Image Segmentation}.
\newblock {\em Annals of Applied Mathematics}, 39(4):406--428, 2023.
\newblock \href {https://doi.org/10.4208/aam.OA-2023-0027}
  {\path{doi:10.4208/aam.OA-2023-0027}}.

\bibitem{moreau1965}
J.-J. Moreau.
\newblock {Proximit\'e et dualit\'e dans un espace hilbertien}.
\newblock {\em Bulletin de la Soci\'et\'e Math\'ematique de France},
  93:273--299, 1965.
\newblock \href {https://doi.org/10.24033/bsmf.1625}
  {\path{doi:10.24033/bsmf.1625}}.

\bibitem{palais1960}
R.~S. Palais.
\newblock {Extending diffeomorphisms}.
\newblock {\em Proceedings of the American Mathematical Society},
  11(2):274--277, 1960.
\newblock \href {https://doi.org/10.1090/S0002-9939-1960-0117741-0}
  {\path{doi:10.1090/S0002-9939-1960-0117741-0}}.

\bibitem{ruizbalet2022interpolation}
D.~Ruiz-Balet, E.~Affili, and E.~Zuazua.
\newblock {Interpolation and approximation via Momentum ResNets and Neural
  ODEs}.
\newblock {\em Systems \& Control Letters}, 162, 2022.
\newblock Article~105182.
\newblock \href {https://doi.org/10.1016/j.sysconle.2022.105182}
  {\path{doi:10.1016/j.sysconle.2022.105182}}.

\bibitem{ruiz2023}
D.~Ruiz-Balet and E.~Zuazua.
\newblock {Neural ODE Control for Classification, Approximation, and
  Transport}.
\newblock {\em SIAM Review}, 65(3):735--773, 2023.
\newblock \href {https://doi.org/10.1137/21M1411433}
  {\path{doi:10.1137/21M1411433}}.

\bibitem{ruizbalet2024control}
D.~Ruiz-Balet and E.~Zuazua.
\newblock {Control of neural transport for normalising flows}.
\newblock {\em Journal de Math\'ematiques Pures et Appliqu\'ees}, 181:58--90,
  2024.
\newblock \href {https://doi.org/10.1016/j.matpur.2023.10.005}
  {\path{doi:10.1016/j.matpur.2023.10.005}}.

\bibitem{scagliotti2023}
A.~Scagliotti.
\newblock {Deep Learning approximation of diffeomorphisms via linear-control
  systems}.
\newblock {\em Mathematical Control and Related Fields}, 13(3):1226--1257,
  2023.
\newblock \href {https://doi.org/10.3934/mcrf.2022036}
  {\path{doi:10.3934/mcrf.2022036}}.

\bibitem{scagliotti2025}
A.~Scagliotti.
\newblock {Minimax Problems for Ensembles of Control-Affine Systems}.
\newblock {\em SIAM Journal on Control and Optimization}, 63(1):502--523, 2025.
\newblock \href {https://doi.org/10.1137/24M167531X}
  {\path{doi:10.1137/24M167531X}}.

\bibitem{simon}
L.~Simon.
\newblock {Lectures on PDE}.
\newblock Lecture notes, Stanford University.
\newblock URL: \url{https://math.stanford.edu/~lms/lecs-on-pde.pdf}.

\bibitem{sussmann1972}
H.~J. Sussmann and V.~Jurdjevic.
\newblock {Controllability of Nonlinear Systems}.
\newblock {\em Journal of Differential Equations}, 12(1):95--116, 1972.
\newblock \href {https://doi.org/10.1016/0022-0396(72)90007-1}
  {\path{doi:10.1016/0022-0396(72)90007-1}}.

\bibitem{tabuada2023}
P.~Tabuada and B.~Gharesifard.
\newblock {Universal Approximation Power of Deep Residual Neural Networks
  Through the Lens of Control}.
\newblock {\em IEEE Transactions on Automatic Control}, 68(5):2715--2728, 2023.
\newblock Correction, \emph{IEEE Transactions on Automatic Control}, 69(7)
  (2024), pp.~4891--4892, \url{https://doi.org/10.1109/TAC.2024.3390099}.

\bibitem{tai2024potts}
X.-C. Tai, H.~Liu, and R.~Chan.
\newblock {PottsMGNet: A Mathematical Explanation of Encoder-Decoder Based
  Neural Networks}.
\newblock {\em SIAM Journal on Imaging Sciences}, 17(1):540--594, 2024.
\newblock \href {https://doi.org/10.1137/23M1586355}
  {\path{doi:10.1137/23M1586355}}.

\bibitem{tai2025unet}
X.-C. Tai, H.~Liu, R.~H. Chan, and L.~Li.
\newblock {A Mathematical Explanation of UNet}.
\newblock {\em Mathematical Foundations of Computing}, 8(5):874--889, 2025.
\newblock \href {https://doi.org/10.3934/mfc.2024040}
  {\path{doi:10.3934/mfc.2024040}}.

\bibitem{tai2025newways}
X.-C. Tai, H.~Liu, R.~H. Chan, and L.~Li.
\newblock {New Ways to Design Deep Neural Networks}.
\newblock In {\em Symposium of the Norwegian AI Society (NAIS 2025)}, volume
  3975 of {\em CEUR Workshop Proceedings}, pages 13--25, 2025.
\newblock URL: \url{https://ceur-ws.org/Vol-3975/paper2.pdf}.

\bibitem{tai2026transformers}
X.-C. Tai, H.~Liu, L.~Li, and R.~H. Chan.
\newblock {A Mathematical Explanation of Transformers}.
\newblock {\em SIAM Journal on Imaging Sciences}, 19(3):1542--1568, 2026.
\newblock \href {https://doi.org/10.1137/25M1768497}
  {\path{doi:10.1137/25M1768497}}.

\bibitem{tvmg2026}
X.-C. Tai, H.~Liu, J.-M. Morel, and R.~H. Chan.
\newblock {Variational Neural Networks: A Unified Framework to Turn Variational
  Models into Deep Neural Networks}.
\newblock arXiv preprint, 2026.
\newblock URL: \url{https://arxiv.org/abs/2612.28323}.

\bibitem{teschl2012}
G.~Teschl.
\newblock {\em Ordinary Differential Equations and Dynamical Systems}, volume
  140 of {\em Graduate Studies in Mathematics}.
\newblock American Mathematical Society, Providence, RI, 2012.
\newblock \href {https://doi.org/10.1090/gsm/140} {\path{doi:10.1090/gsm/140}}.

\bibitem{turbiner1999superposition}
A.~Turbiner and P.~Winternitz.
\newblock Solutions of nonlinear differential and difference equations with
  superposition formulas.
\newblock {\em Letters in Mathematical Physics}, 50(3):189--201, 1999.
\newblock \href {https://doi.org/10.1023/A:1007602926351}
  {\path{doi:10.1023/A:1007602926351}}.

\bibitem{xu2019layer}
J.~Xu, X.~Sun, Z.~Zhang, G.~Zhao, and J.~Lin.
\newblock {Understanding and Improving Layer Normalization}.
\newblock In {\em Advances in Neural Information Processing Systems},
  volume~32, 2019.
\newblock URL:
  \url{https://proceedings.neurips.cc/paper/2019/hash/2f4fe03d77724a7217006e5d16728874-Abstract.html}.

\bibitem{zhang2020ode}
H.~Zhang, X.~Gao, J.~Unterman, and T.~Arodz.
\newblock {Approximation Capabilities of Neural ODEs and Invertible Residual
  Networks}.
\newblock In {\em Proceedings of the 37th International Conference on Machine
  Learning}, volume 119 of {\em Proceedings of Machine Learning Research},
  pages 11086--11095, 2020.
\newblock URL: \url{https://proceedings.mlr.press/v119/zhang20h.html}.

\bibitem{zhou2020universality}
D.-X. Zhou.
\newblock {Universality of deep convolutional neural networks}.
\newblock {\em Applied and Computational Harmonic Analysis}, 48(2):787--794,
  2020.
\newblock \href {https://doi.org/10.1016/j.acha.2019.06.004}
  {\path{doi:10.1016/j.acha.2019.06.004}}.

\end{thebibliography}

\end{document}